\documentclass[10pt,twocolumn,letterpaper]{article}

\usepackage[pagenumbers]{cvpr} 
\usepackage{marvosym} 

\usepackage{cuted}

\usepackage{currfile} 
\usepackage{multirow}

\usepackage{xspace}
\newcommand{\method}{RoboKata\xspace}
\newcommand{\bench}{RoboKata-Bench\xspace}
\newcommand{\reading}{Demo Cross-Attention\xspace}
\newcommand{\foresight}{Foresight Indexing\xspace}

\usepackage{tikz}
\usetikzlibrary{positioning,arrows.meta,fit,calc,backgrounds,decorations.pathreplacing,shapes.geometric}

\definecolor{bpOurs}{RGB}{0,114,178}      
\definecolor{bpPrior}{RGB}{213,94,0}      
\definecolor{bpData}{RGB}{0,158,115}      
\definecolor{bpAccent}{RGB}{230,159,0}    
\definecolor{bpGray}{RGB}{110,110,110}    
\definecolor{bpLight}{RGB}{238,238,238}   
\colorlet{bpOursFill}{bpOurs!18}
\colorlet{bpPriorFill}{bpPrior!15}
\colorlet{bpDataFill}{bpData!15}

\tikzset{
  bp/base/.style   ={draw=black!70, line width=0.5pt, rounded corners=2pt, align=center,
                     font=\sffamily\scriptsize, minimum height=0.6cm, inner sep=3pt},
  bp/module/.style ={bp/base, fill=white},
  bp/frozen/.style ={bp/base, fill=bpLight, draw=bpGray, text=black!80},
  bp/ours/.style   ={bp/base, fill=bpOursFill, draw=bpOurs, line width=0.7pt},
  bp/prior/.style  ={bp/base, fill=bpPriorFill, draw=bpPrior},
  bp/data/.style   ={bp/base, fill=bpDataFill, draw=bpData},
  bp/todo/.style   ={bp/base, dashed, draw=bpGray, text=bpGray},
  bp/flow/.style   ={-{Latex[length=1.6mm]}, line width=0.6pt, black!75},
  bp/note/.style   ={font=\sffamily\tiny, text=bpGray, align=center},
  bp/panel/.style  ={font=\sffamily\footnotesize\bfseries, anchor=west},
  bp/frame/.style  ={draw=black!70, fill=white, line width=0.4pt},
}

\usetikzlibrary{patterns}
\definecolor{rkDemo}{HTML}{3D6EA8}   
\definecolor{rkObs}{HTML}{F28C28}    
\definecolor{rkComp}{HTML}{8E6CC4}   
\definecolor{rkAct}{HTML}{4A9A3C}    
\definecolor{rkSem}{HTML}{0E7C86}    

\newcommand{\va}{\mathbf{a}}
\newcommand{\vx}{\mathbf{x}}
\newcommand{\vz}{\mathbf{z}}
\newcommand{\vH}{\mathbf{H}}
\newcommand{\vT}{\mathbf{T}}
\newcommand{\vZ}{\mathbf{Z}}
\newcommand{\vo}{\mathbf{o}}
\newcommand{\vv}{\mathbf{v}}
\newcommand{\vu}{\mathbf{u}}
\newcommand{\veps}{\boldsymbol{\epsilon}}

\usepackage{colortbl}
\definecolor{oursrow}{gray}{0.92}
\usepackage{tabularx}
\newcolumntype{Y}{>{\centering\arraybackslash\leavevmode}X}

\definecolor{cvprblue}{rgb}{0.21,0.49,0.74}
\usepackage[pagebackref,breaklinks,colorlinks,allcolors=cvprblue]{hyperref}

\def\confName{CVPR}
\def\confYear{2027}

\title{Watching the Demo, or Ignoring It? Demonstration-Faithful In-Context Imitation for World Action Models}

\author{
Haoyu Zhao$^{1,*}$ \quad Shanrui Xie$^{1,*}$ \quad Xingyao Lin$^{2}$ \quad Pin Tang$^{3}$ \quad Xudong Wang$^{1}$ \\
Guibin Zhang$^{1}$ \quad Yeying Jin$^{1,\text{\Letter}}$ \quad Ziyi Ye$^{2,\text{\Letter}}$ \quad Shuicheng Yan$^{1}$ \\[6pt]
{\normalsize $^{1}$National University of Singapore \quad $^{2}$Fudan University \quad $^{3}$Shanghai Jiao Tong University} \\[6pt]
{\footnotesize $^{*}$\,Equal contribution \qquad $^{\text{\Letter}}$\,Corresponding author}
}

\begin{document}
\maketitle
\begin{strip}
\centering
\includegraphics[width=\linewidth]{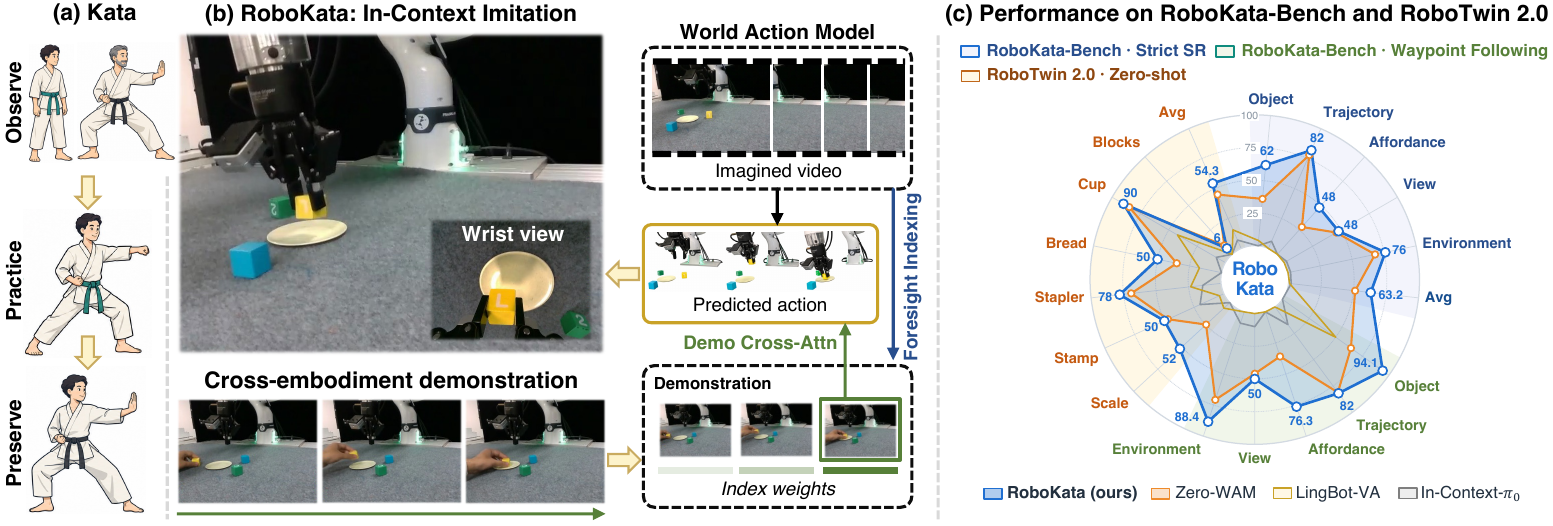}
\captionsetup{hypcap=false}
\captionof{figure}{
\textbf{\method lets the demonstration guide the actions, not only the imagination.}
(a) Kata: observe, practice and preserve a form.
(b) \method imagines the future, indexes the cross-embodiment demonstration with it (\foresight), and lets the action read the indexed frames (\reading).
(c) Success rates (\%) on \bench and six unseen RoboTwin~2.0 tasks.
}
\label{fig:teaser}
\captionsetup{hypcap=true}
\end{strip}
\begin{abstract}
In-context imitation lets a robot policy perform an unseen task from a single demonstration without finetuning.
World action models (WAMs) acquire this ability by predicting the future video and decoding actions from it.
Yet such policies are evaluated by task success, which hides whether the demonstration is followed: the strongest of them selects the demonstrated object but often leaves its route.
The reason is that existing in-context WAMs decode the action from imagined frames without attending to the demonstration, which thus shapes what the robot imagines more than what it does.
We present \method, an in-context WAM whose actions stay faithful to the demonstration.
\reading lets the action branch read frozen DINOv2 tokens of the demonstration through a gated cross-attention.
\foresight predicts the future in the same feature space and uses this prediction to index the demonstration frames that the next action reads, without alignment labels.
\method is trained on counterfactual pairs that change the demonstration along one axis at a time.
To measure demonstration use, we build \bench, which fixes the query scene, changes the demonstration along five axes, and counts a trial as a strict success only if the robot passes the demonstrated waypoints.
On \bench, \method matches the strongest baseline in task success and raises the strict success rate from 51.2\% to 63.2\%.
With human-video prompts, it also raises the zero-shot success rate on six unseen RoboTwin~2.0 tasks from 45.0\% to 54.3\%.
Project page: \href{https://gulucaptain.github.io/RoboKata/}{https://gulucaptain.github.io/RoboKata/}.
\end{abstract}

\section{Introduction}
\label{sec:intro}

\begin{flushright}
{\small\itshape ``Kata wa tadashiku, jissen wa betsumono.''\\
(Perform kata correctly; actual combat is another matter.)}\\
{\small --- Gichin Funakoshi, \textit{Sh\=ot\=o Nij\=u Kun}}
\end{flushright}

\noindent In-context imitation promises that a robot policy, given a single demonstration at test time, can reproduce the demonstrated task in its own scene without any parameter update. A person can then specify a task by showing it: which of three similar cups to move, where to grasp the bottle, which side of a vase to pass.
Language models made such in-context learning routine, and two families of robot policies now acquire it. Vision-language-action models (VLAs) place demonstrations in their context: ICRT~\cite{icrt} prompts a transformer with demonstration trajectories, and RICL~\cite{ricl} retrieves demonstrations into a pre-trained $\pi_0$~\cite{pi0}. World action models (WAMs) such as Zero-WAM~\cite{zerowam} and SimpleICL~\cite{simpleicl} predict the future video of the task together with the actions, condition this prediction on demonstration videos, and reach unseen tasks without finetuning.

Yet both families are mostly evaluated by task success, which cannot tell whether a policy keeps this promise.
When the scene holds one reachable object and one sensible way to act, the observation alone determines the action, so a policy can succeed \textit{without watching the demonstration}.
The demonstration matters in the other scenes, where it alone decides which object to move, where to grasp it, or on which side to pass an obstacle. As shown in Table~\ref{tab:main}, the strongest in-context policy selects the demonstrated object almost always but keeps to its route far less often. We check this route with one to three waypoints per task, in a query scene whose objects are placed differently from the demonstration, rather than by matching the exact trajectory.

The main reason is \textit{how the demonstration reaches the action.} VLAs often read a few sparse frames~\cite{ricl}, which carry little of the demonstrated route.
WAMs read the whole demonstration video, but only to imagine, not to act. Zero-WAM~\cite{zerowam} places the demonstration in the context of a causal video model and lets the video tokens attend to it, but not the action tokens. Each action chunk is instead decoded from the video chunk it has just imagined, so the demonstration reaches the action only through imagination. We attribute the lost route to two properties of this imagination. \textit{First}, it is learned in the latent space of a video autoencoder, which favors appearance over the state of the task: the target object stands out in the imagined frames, while the later route is easily lost. \textit{Second}, nothing tells the model which part of the demonstration matches its current step. The policy thus follows a new route when it is the only change, but loses it once the object or the grasp point also changes.

\begin{figure*}[t]
    \centering
    \includegraphics[width=1.0\linewidth]{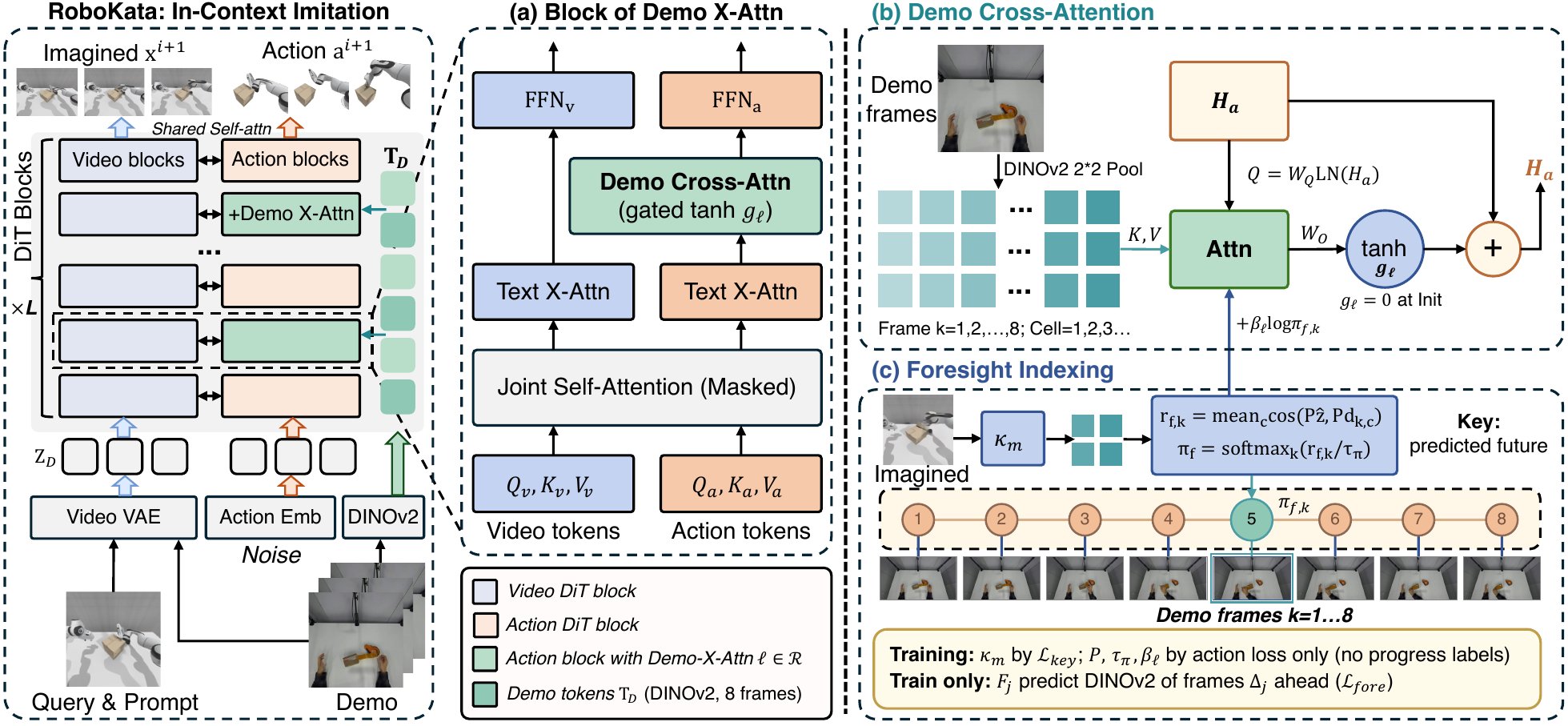}
    \caption{\textbf{Overview of \method.} The demonstration enters twice. Its autoencoder latents $\mathbf{Z}_D$ form a prefix that only the video branch attends to, and the action chunk is decoded from the predicted video chunk. A frozen DINOv2 also encodes demonstration frames into time-indexed tokens $\mathbf{T}_D$, which the action branch reads directly in the Demo X-Attn blocks (a) through gated \reading (b). \foresight (c) predicts DINOv2 features of the imagined frame, compares them with each demonstration frame, and biases this attention toward the matching frame, without alignment labels. During training only, heads $F_j$ predict DINOv2 features of future frames.}
    \label{fig:overview}
\end{figure*}

What the policy needs from the demonstration changes as the robot moves: the grasp at the object, then the route with the object in hand. We present \textbf{\method}, an in-context world action model for demonstration-faithful imitation, which adds two components to a causal WAM. \textbf{\reading} gives the action branch its own path to the demonstration: the action reads a few frozen DINOv2~\cite{dinov2} tokens of the demonstration frames through a gated cross-attention, and the original path through the imagined video is kept.
This path shows the whole demonstration at every step, but not which part matches the next step. \textbf{\foresight} lets the model find this part with its own imagination: the WAM also predicts its future in the same DINOv2 space, and the similarity of this prediction to every demonstration frame gives a soft index that biases the cross-attention.
The index is learned end to end without alignment labels and adds no backbone pass at inference.

Reading the demonstration does not by itself teach the policy to follow it. When the demonstration and the query share one route in every training pair, the query observation alone predicts the target action, and the policy has no reason to consult the demonstration. \method therefore trains on \textit{counterfactual pairs}, which hold the query scene fixed and change a robot demonstration along one axis at a time.
If the demonstration manipulates another object or follows another trajectory, the task changes, and so does the target action. A new camera view or environment instead leaves the task intact, and the target action stays unchanged.
Unlike SimpleICL~\cite{simpleicl}, which asks the policy to ignore low-level motion details, \method thus learns to follow the demonstrated route whenever this route is part of the task.

To measure whether a policy uses the demonstration, we build \textbf{\bench}, which fixes the query scene and changes a robot demonstration along one of five axes: object, trajectory, affordance, view and environment. The trajectory and affordance axes change the route and the grasp point, and a trial counts as a strict success only if the robot also passes the demonstrated waypoints. Under plain task success, Zero-WAM, the strongest baseline, and \method are on par with 81.6\% and 80.4\%. Yet Zero-WAM selects the demonstrated object in 99.2\% of trials and passes the waypoints in only 60.1\% of its correct grasps. As shown in Fig.~\ref{fig:teaser}, \method raises this rate to 77.0\% and the strict success rate from 51.2\% to 63.2\%. With human-video demonstrations, it lifts the success rate on six unseen RoboTwin~2.0~\cite{robotwin2} tasks from 45.0\% to 54.3\%, and improves over Zero-WAM on IG-10K~\cite{imitatorgame}. On a real robot, it raises the success of check-mark drawing from 16.0\% to 32.0\%. Demo-conditioned policies should be judged by whether they follow the demonstration, not only by whether the task succeeds. Our contributions are:

\begin{itemize}
\item We propose \method, a framework for demonstration-faithful in-context imitation with world action models. Its core idea is to let the demonstration guide not only the imagined video but also the actions, and to let the model's imagination decide which part of it the actions follow.
\item We introduce \foresight, which uses the future predicted in the DINOv2 space as an online query to index the demonstration without alignment labels, and \reading, a gated path through which the action reads the frozen tokens of the demonstration.
\item We construct counterfactual demonstration pairs that teach the policy to follow a new object or trajectory and to ignore a new view or environment, together with \bench, which tests demonstration use along five axes under a waypoint-based success criterion. \method achieves the best results on \bench and on the unseen RoboTwin~2.0 tasks, and improves over Zero-WAM, the strongest baseline, on IG-10K.
\end{itemize}

\section{Related Work}
\label{sec:related}

\paragraph{Vision-language-action models.}
VLAs map observations and language instructions to actions with one network, trained on large robot datasets~\cite{oxe,octo,rdt} and often initialized from a vision-language model~\cite{rt2,openvla,cogact,pi0,pi05,gr00t}. Recent VLAs also predict future images or latent states before acting~\cite{cotvla,dreamvla,vlajepa,flare}. Their context usually holds a short history of the robot's own observations, which ContextVLA~\cite{contextvla} and RoboTTT~\cite{robottt} extend to many frames. We instead condition the policy on a demonstration of the task, and ask whether its actions follow the demonstration.

\paragraph{World action models.}
Video generators carry strong priors on how scenes evolve. Early methods recover actions from generated video plans~\cite{unipi,avdc,zhang2025eden,zhao2026dynamictrl}, or pre-train policies on video prediction~\cite{gr1,vpp,zhao2026lstd,zhao2024magdiff,zheng2026refocuseraser}. World action models (WAMs) predict future video and actions jointly~\cite{pad,uwm,cosmospolicy,dreamzero,vpp2,li2026causal}, usually initialized from a video generator such as Wan~\cite{wan}. Zero-WAM~\cite{zerowam} places a demonstration in the context of a WAM and decodes actions from the predicted video, ViGAR~\cite{vigar} conditions a WAM on visual subgoals, and SimpleICL~\cite{simpleicl} compresses the demonstration into learned tokens. Frozen visual features are used to align DiT~\cite{repa} and WAMs~\cite{agra} and to plan~\cite{dinowm}. HOST~\cite{chen2026robots} lets the action read demonstration latents aligned offline, whereas \method reads DINOv2~\cite{dinov2} tokens and indexes them with its predicted future.

\paragraph{In-context imitation for robot policies.}
Demonstration-conditioned policies specify a task by showing it~\cite{jang2022bc,vima,vid2robot}. In-context imitation learning places demonstrations in the context of a sequence model~\cite{icrt,kat,instantpolicy}, and retrieval equips pre-trained VLAs with this ability~\cite{ricl,ravla,victr,park2026retrieve}. Human videos serve as prompts through point tracks, generated videos or direct conditioning~\cite{atm,gen2act,humanprompt}, and world models infer the goal of an unseen task from one demonstration~\cite{osviwm,he2026demo}. Explicitly aligning the demonstration with the execution often needs extra supervision, such as the cycle-consistency loss of Vid2Robot~\cite{vid2robot} or the stage labels of PACE~\cite{pace}, whereas \method looks up its own predicted future. The Imitator Game~\cite{imitatorgame} benchmarks imitation beyond action prediction, whereas \bench changes the demonstration along one controlled axis at a time.

\section{Method}
\label{sec:method}

Given a demonstration video $D$, the robot's observation history, and a language prompt, \method predicts the next video chunk and the next action chunk that repeat the demonstrated task in the robot's own scene, as shown in Fig.~\ref{fig:overview}. The model builds on a causal in-context world action model, reviewed in \cref{sec:prelim}.
In \cref{sec:reading}, \reading gives the action branch a direct path to the demonstration. 
Because this path exposes the whole demonstration at every step, \foresight tells the action where to look. It predicts where the robot will be next, in the same feature space as the demonstration tokens, and steers the action's attention toward the demonstration frames that match this prediction, as described in detail in \cref{sec:foresight}.

\subsection{Preliminaries}
\label{sec:prelim}

\paragraph{Video-action model with a demonstration in context.}
Our base model~\cite{zerowam} turns the Wan-2.2 video backbone~\cite{wan} into a causal video-action model. A robot episode is encoded by the video autoencoder into latent frames, grouped into chunks $\vx^1, \ldots, \vx^N$ of $n_c$ latent frames each, and its actions are grouped into chunks $\va^1, \ldots, \va^N$ aligned with the video chunks. The demonstration is encoded by the same autoencoder into clean latent tokens $\vZ_D$, placed before the robot's own chunks with their own positional offset and text embedding. Given the history up to chunk $i$ and the condition $\mathcal{C}$, the model factorizes the next chunk as
\begin{equation}
  \begin{aligned}
  p(\vx^{i+1}, \va^{i+1} \mid \cdot) = \;& p_{\text{vid}}\big(\vx^{i+1} \mid \vx^{\le i}, \va^{\le i}, \mathcal{C}\big) \\
  \cdot\; & p_{\text{act}}\big(\va^{i+1} \mid \vx^{\le i+1}, \va^{\le i}\big),
  \end{aligned}
  \label{eq:factor}
\end{equation}
where $\mathcal{C}$ holds the task instruction and the demonstration, and enters $p_{\text{vid}}$ only.
Video tokens and action tokens share one transformer of $L$ layers with two sets of weights: each kind of token has its own projections and feed-forward layers, and the two interact only through self-attention, as shown in Fig.~\ref{fig:overview}(a).
The attention mask enforces two constraints. First, the tokens of $\vZ_D$ attend to each other bidirectionally and are visible to the video tokens, but not to the action tokens. Second, the action tokens of latent frame $f$ attend only to the clean video tokens of frames up to $f$. Each action chunk is therefore decoded from the video chunk that has just been predicted, so the action branch acts as an inverse-dynamics model, and a demonstrated route reaches the action only through this predicted video chunk.

\paragraph{Training objectives.}
Both branches are trained with flow matching. For a chunk $\vx$, noise $\veps \sim \mathcal{N}(\mathbf{0}, \mathbf{I})$ and a flow time $\tau \in [0,1]$, the noisy chunk is $\vx^\tau = \tau \vx + (1-\tau)\veps$, and the network $\vv_\theta$ regresses the velocity $\vu(\vx^\tau \mid \vx)$:
\begin{equation}
  \mathcal{L}_{\text{vid}} = \mathbb{E}_{\tau,\veps}\,\big\| \vv_\theta(\vx^{i+1,\tau}, \tau) - \vu(\vx^{i+1,\tau} \mid \vx^{i+1}) \big\|^2 .
  \label{eq:fm}
\end{equation}
The action loss $\mathcal{L}_{\text{act}}$ is defined in the same way on the action chunks. The base model is also trained with an in-context future prediction (IFP) objective, used for training only. An MLP fuses the hidden states of the video tokens from a set $\mathcal{M}$ of layers into $\tilde{\vH}$, from which $J$ light transformer blocks denoise future autoencoder latents with the flow-matching loss. Block $j$ targets the frame \mbox{$\Delta_j = (1 + (j-1)s)\,n_c$} latent frames ahead, and its loss is weighted by $w_j$.

\subsection{\reading}
\label{sec:reading}

As shown in Fig.~\ref{fig:overview}(b), \reading gives the action branch a direct view of the demonstration. Attending to $\vZ_D$ would expose the action to every autoencoder latent, which is dominated by appearance at full spatial resolution.
The action instead reads a small set of demonstration tokens that summarize what happens in the demonstration.

\paragraph{Demonstration tokens.}
We split the demonstration uniformly in time into $N_D$ segments and take the middle frame $\vo^D_k$ of each segment, $k = 1, \ldots, N_D$, from one external camera. 
A frozen DINOv2 encoder~\cite{dinov2} $\phi$ maps each frame to patch features, which capture object identity and layout while being largely insensitive to texture and lighting. We keep $\phi$ frozen so that the demonstration tokens and the foresight targets of \cref{sec:foresight} stay in one fixed space, and average-pool the patch features onto a coarse grid of $G$ cells, which keeps where each feature lies but drops fine appearance:
\begin{equation}
  \mathbf{d}_{k,c} = \mathrm{Pool}_c\big(\phi(\vo^D_k)\big), \qquad c = 1, \ldots, G .
  \label{eq:demo}
\end{equation}
Each demonstration token concatenates the feature with one-hot codes of its frame and its cell, $\mathbf{t}_{k,c} = [\mathbf{d}_{k,c}; \mathbf{e}_k; \mathbf{e}_c]$, so that $\vT_D = \{\mathbf{t}_{k,c}\}$ keeps when and where each feature was observed.
With $N_D = 8$ and $G = 4$ (a $2 \times 2$ grid), this gives $N_D \times G = 32$ tokens, computed once per episode.

\paragraph{Gated cross-attention.}
The action tokens read $\vT_D$ through a cross-attention path of their own, which leaves the base model unchanged at the start of training. In each layer $\ell$ of a set $\mathcal{R}$, the action tokens $\vH_a$ are updated by a gated cross-attention~\cite{flamingo} over the demonstration tokens:
\begin{equation}
  \begin{aligned}
  \vH_a &\leftarrow \vH_a + \tanh(g_\ell)\, \mathbf{W}_O\, \mathrm{Attn}(\mathbf{Q}, \mathbf{K}, \mathbf{V}), \\
  \mathbf{Q} &= \mathbf{W}_Q \mathrm{LN}(\vH_a),\;\; \mathbf{K} = \mathbf{W}_K \vT_D,\;\; \mathbf{V} = \mathbf{W}_V \vT_D,
  \end{aligned}
  \label{eq:xattn}
\end{equation}
where the projections $\mathbf{W}_{Q,K,V,O}$ are bias-free and, like the gate $g_\ell$, specific to layer $\ell$. The block sits between the text cross-attention and the feed-forward of the action tokens.

Two choices make this path safe to add. First, every gate $g_\ell$ starts at zero, so training starts exactly from the base model, and a gate opens only where reading the demonstration lowers the action loss. Second, during training we replace $\vT_D$ of a sample, codes included, by zeros with probability $\rho$. Since the projections have no bias, the residual in \cref{eq:xattn} then vanishes, and the model keeps the ability to act from the video branch alone. The original path is untouched: the video tokens still attend to $\vZ_D$, so the action receives both the predicted chunk and the demonstration itself, and $p_{\text{act}}$ in \cref{eq:factor} is now also conditioned on $\vT_D$.
The frame code $\mathbf{e}_k$ tells the action from which frame a token comes, but not which frame matches the robot's next step.

\subsection{\foresight}
\label{sec:foresight}

\reading shows the action the whole demonstration at every step, but only a small part matters at any moment. Which part matters depends on where the robot is going next, and a WAM already predicts this. As shown in Fig.~\ref{fig:overview}(c), \foresight uses this prediction to query the demonstration, without alignment supervision.

\paragraph{Semantic foresight.}
To compare what the model imagines with the demonstration tokens, the backbone states must describe the scene in the space of $\phi$.
The IFP objective instead predicts autoencoder latents, which reward texture and lighting as much as the state of the task. We keep its layers $\mathcal{M}$, offsets $\Delta_j$ and weights $w_j$, but replace its target with the pooled DINOv2 features of the future frame and its denoising blocks with light regression heads $F_j$, one for each offset:
\begin{equation}
  \mathcal{L}_{\text{fore}} = \sum_{j=1}^{J} \frac{w_j}{|\mathcal{V}_j|} \sum_{(f,c) \in \mathcal{V}_j} \delta\big(F_j(\tilde{\vH}_{f,c}),\, \vz_{f+\Delta_j,c}\big),
  \label{eq:fore}
\end{equation}
where $\tilde{\vH}_{f,c}$ is the fused state of the noisy video tokens, pooled onto cell $c$ of latent frame $f$, $\vz_{f,c} = \mathrm{Pool}_c\big(\phi(\vo_f)\big)$ is the feature of the robot's external camera frame, $\delta(\mathbf{a}, \mathbf{b}) = 1 - \cos(\mathbf{a}, \mathbf{b})$, and $\mathcal{V}_j$ holds the positions whose target lies inside the episode. Since $\phi$ is the encoder of \cref{eq:demo}, the backbone now describes its future in the space of the demonstration tokens. The heads $F_j$ only shape these states and are dropped after training, whereas the index takes its query from the keying heads that we introduce next.

\paragraph{Keys from the predicted chunk.}
To index the demonstration, each read layer needs a description of where the current action chunk leads. We attach a keying head $\kappa_m$ to the fused layer $m \in \mathcal{M}$ that most closely precedes each read layer. It reads the clean video tokens $\vH^m_{v,f}$ of latent frame $f$ and predicts the DINOv2 features of that frame:
\begin{equation}
  \begin{aligned}
  \hat{\vz}^m_{f,c} &= \kappa_m\big(\mathrm{Pool}_c(\vH^m_{v,f})\big), \\
  \mathcal{L}_{\text{key}} &= \sum_{m} \frac{1}{|\mathcal{V}_0|} \sum_{(f,c) \in \mathcal{V}_0} \delta\big(\hat{\vz}^m_{f,c},\, \vz_{f,c}\big),
  \end{aligned}
  \label{eq:key}
\end{equation}
where $\mathcal{V}_0$ holds the positions with a recorded target. 
Unlike $F_j$, the key does not look further ahead: it describes frame $f$ itself, the frame that the action tokens of frame $f$ attend to. During training this is the recorded frame, and at inference it is the frame that the model has just imagined, so the key acts as foresight only at inference. In both cases the key agrees with the video from which the action is decoded, and what it adds is not a view of the robot's scene but a pointer to the matching part of the demonstration.
The heads and their layer pairing are detailed in the Appendix.

\paragraph{Indexing the demonstration.}
Comparing the key with every demonstration frame gives a soft index:
\begin{equation}
  \begin{aligned}
  r_{f,k} &= \frac{1}{G} \sum_{c=1}^{G} \cos\big(\mathbf{P}\,\mathrm{sg}(\hat{\vz}^m_{f,c}),\, \mathbf{P}\mathbf{d}_{k,c}\big), \\
  \pi_{f,k} &= \frac{\exp(r_{f,k}/\tau_{\pi})}{\sum_{k'=1}^{N_D} \exp(r_{f,k'}/\tau_{\pi})},
  \end{aligned}
  \label{eq:score}
\end{equation}
where $\mathbf{P}$ and $\tau_{\pi}$ are learned and $\mathrm{sg}$ is the stop-gradient, so the index does not alter the keys. Each read layer computes its own index, and we omit the layer index of $r$ and $\pi$. The index enters \cref{eq:xattn} as a bias on the logit between an action token $\mathbf{h}$ of frame $f$ and demonstration token $\mathbf{t}_{k,c}$:
\begin{equation}
  \alpha_{\mathbf{h},(k,c)} = \frac{(\mathbf{W}_Q \mathrm{LN}(\mathbf{h}))^{\top} \mathbf{W}_K \mathbf{t}_{k,c}}{\sqrt{d_h}} + \beta_\ell \log \pi_{f,k},
  \label{eq:bias}
\end{equation}
where $d_h$ is the head dimension. The strength $\beta_\ell$ starts at zero, so the index, whose cell-wise comparison assumes a similar camera placement, is used only where it lowers the action loss.
The index $\pi_f$ is thus the model's own estimate of where frame $f$ of the next chunk lies in the demonstration, which we inspect in the ablations. Unlike methods that look up the current state or plan toward an inferred goal~\cite{he2026demo}, \foresight looks up the predicted future.

\subsection{Training and Inference}
\label{sec:train}
We train all components of \method jointly with
\begin{equation}
  \mathcal{L} = \mathcal{L}_{\text{vid}} + \mathcal{L}_{\text{act}} + \lambda_{\text{fore}} \mathcal{L}_{\text{fore}} + \lambda_{\text{key}} \mathcal{L}_{\text{key}} .
  \label{eq:loss}
\end{equation}
The first two terms are the objectives of the base model, $\mathcal{L}_{\text{fore}}$ takes the place of the latent IFP loss, and $\mathcal{L}_{\text{key}}$ gives the index its query. Neither the read path nor the index has a loss of its own: the gates $g_\ell$, the projection $\mathbf{P}$, the temperature $\tau_\pi$ and the strengths $\beta_\ell$ are trained end to end by \cref{eq:loss}, without any alignment label. The model thus learns to read the demonstration, and where to read it, only to the extent that this improves the predictions that it is trained on. 

At inference, the demonstration is encoded once per episode into $\vZ_D$ and $\vT_D$. For every chunk, the video branch first denoises its chunk. Its final pass on the denoised chunk, which the base model already runs to write the KV cache, also evaluates the keying heads and stores $\log \pi$. The action branch then denoises its chunk, reading $\vT_D$ through \cref{eq:bias} with the stored index. The heads $F_j$ are dropped, so \method adds no backbone pass to the base model.
\begin{table*}[t]
\centering
\caption{\textbf{Quantitative comparison on \bench.}
We report the success rate (\%) of four consecutive stages, each conditioned on the previous ones: selecting the demonstrated object (Sel.), grasping it correctly (Grasp), passing the demonstrated waypoints in order (Way.), and placing it stably (Place).
SR is the strict success rate over all four stages, Avg. is the mean SR over the five axes, and -- marks a stage no trial reaches. The best and second-best SR are marked in bold and underlined.}
\label{tab:main}
\scriptsize
\setlength{\tabcolsep}{1.6pt}
\resizebox{\textwidth}{!}{%
\begin{tabular}{l|ccccc|ccccc|ccccc|ccccc|ccccc|c}
\toprule
\multirow{3}{*}{Methods} & \multicolumn{15}{c|}{Following $\uparrow$} & \multicolumn{10}{c|}{Invariance $\uparrow$} & \multirow{3}{*}{Avg. $\uparrow$} \\
\cmidrule(lr){2-16} \cmidrule(lr){17-26}
 & \multicolumn{5}{c|}{Object} & \multicolumn{5}{c|}{Trajectory} & \multicolumn{5}{c|}{Affordance} & \multicolumn{5}{c|}{View} & \multicolumn{5}{c|}{Environment} & \\
 & Sel. & Grasp & Way. & Place & \textbf{SR} & Sel. & Grasp & Way. & Place & \textbf{SR} & Sel. & Grasp & Way. & Place & \textbf{SR} & Sel. & Grasp & Way. & Place & \textbf{SR} & Sel. & Grasp & Way. & Place & \textbf{SR} & \\
\midrule
In-Context-$\pi_0$ & 10.0 & 0.0 & -- & -- & 0.0 & 90.0 & 40.0 & 16.7 & 100.0 & 6.0 & 48.0 & 0.0 & -- & -- & 0.0 & 58.0 & 34.5 & 10.0 & 100.0 & 2.0 & 52.0 & 42.3 & 9.1 & 100.0 & 2.0 & 2.0 \\
\midrule
LingBot-VA~\cite{li2026causal} & 22.0 & 36.4 & 50.0 & 100.0 & 4.0 & 90.0 & 71.1 & 0.0 & -- & 0.0 & 56.0 & 7.1 & 0.0 & -- & 0.0 & 58.0 & 65.5 & 0.0 & -- & 0.0 & 78.0 & 69.2 & 0.0 & -- & 0.0 & 0.8 \\
Zero-WAM~\cite{zerowam} & 96.0 & 58.3 & 64.3 & 100.0 & \underline{36.0} & 100.0 & 96.0 & 81.2 & 100.0 & \underline{78.0} & 100.0 & 78.0 & 35.9 & 100.0 & \underline{28.0} & 100.0 & 100.0 & 46.0 & 100.0 & \underline{46.0} & 100.0 & 96.0 & 70.8 & 100.0 & \underline{68.0} & \underline{51.2} \\
\midrule
\rowcolor{oursrow}
\textbf{\method (ours)} & 98.0 & 69.4 & 94.1 & 96.9 & \textbf{62.0} & 100.0 & 100.0 & 82.0 & 100.0 & \textbf{82.0} & 100.0 & 76.0 & 76.3 & 82.8 & \textbf{48.0} & 100.0 & 96.0 & 50.0 & 100.0 & \textbf{48.0} & 100.0 & 86.0 & 88.4 & 100.0 & \textbf{76.0} & \textbf{63.2} \\
\bottomrule
\end{tabular}%
}
\end{table*}

\section{Experiments}
\label{sec:exp}

\subsection{Benchmarks and Setup}
\label{sec:exp_setup}
\label{sec:exp_bench}

\paragraph{\bench.}
\bench probes demonstration use along five axes: \emph{object}, \emph{trajectory}, \emph{affordance}, \emph{view} and \emph{environment}, with five tasks per axis. The first three are \emph{Following} axes, on which the demonstration changes the task, and the last two are \emph{Invariance} axes, on which the task stays the same. Every case pairs a robot demonstration with a query scene $S_q$ that places the objects at different positions and admits at least two tasks, differing in the object, the route or the grasp point, so only the demonstration determines the intended one.
On all five axes, a trial counts as a strict success only if the robot completes the intended task and passes, in order, through the one to three waypoints of the demonstrated trajectory, fixed in the table frame.
We run 10 trials per task, or 250 per method, under each of three seeds in SAPIEN with a Franka Panda arm. The tasks, the scoring criteria and the data split are given in the Appendix.

\paragraph{Evaluation protocols on public benchmarks.}
Besides \bench, we evaluate on RoboTwin~2.0~\cite{robotwin2} and IG-10K~\cite{imitatorgame}, where the demonstration is a human video rather than a robot episode.
On RoboTwin~2.0, we follow its official protocol and report results on six held-out tasks.\footnote{We omit open microwave~\cite{zerowam} due to a reported physics artifact.}
On IG-10K, we use the simulation domain, train under the C15 setting of 15 tasks and 750 human videos, and evaluate zero-shot on its five held-out tasks at all four difficulty levels, with 10 trials for each of the 20 task-level pairs.

\paragraph{Baselines and implementation.}
We compare \method against VLA-based and WAM-based policies.
The former are $\pi_{0.5}$~\cite{pi05} and ``In-Context-$\pi_0$'', an in-context variant that we build on $\pi_0$~\cite{pi0}.
The latter are OSVI-WM~\cite{osviwm}, WAN-Action~\cite{zerowam}, LingBot-VA~\cite{li2026causal} and Zero-WAM~\cite{zerowam}, and we also include ACT with a DINOv2 encoder~\cite{act}.
On \bench, we report In-Context-$\pi_0$, LingBot-VA and Zero-WAM, all prompted with the demonstration, while $\pi_{0.5}$, WAN-Action and LingBot-VA take a text instruction on the public benchmarks.
\method is initialized from the pre-trained checkpoint of Zero-WAM and uses its RoboTwin~2.0 training data.
Counterfactual pairs are used only on \bench, where all models share the seen split, and are detailed in the Appendix with the limitations.

\begin{table}[t]
\centering
\caption{\textbf{Zero-shot comparison on RoboTwin~2.0.}
We report the success rate (\%) on six held-out tasks, and \emph{Cond.} is the prompt type, a text instruction or a human video.
The best and second-best results are marked in bold and underlined, respectively.}
\label{tab:transfer_rt}
\small
\setlength{\tabcolsep}{2pt}
\resizebox{\linewidth}{!}{%
\begin{tabular}{ll|*{6}{c}|c}
\toprule
Methods & Cond. & Scale & Stamp & Stapler & Bread & Cup & Blocks & Avg. $\uparrow$ \\
\midrule
ACT/DINOv2~\cite{act} & Demo & 0.0 & 0.0 & 0.0 & 2.0 & 4.0 & 0.0 & 1.0 \\
\midrule
In-Context-$\pi_0$ & Demo & 0.0 & 20.0 & 14.0 & 0.0 & 8.0 & 0.0 & 7.0 \\
$\pi_{0.5}$~\cite{pi05} & Text & 6.0 & 14.0 & 66.0 & 4.0 & 46.0 & 0.0 & 22.7 \\
\midrule
OSVI-WM~\cite{osviwm} & Demo & 0.0 & 0.0 & 6.0 & 0.0 & 0.0 & 0.0 & 1.0 \\
WAN-Action~\cite{zerowam} & Text & 3.0 & 7.3 & 10.7 & 15.3 & 38.3 & 0.0 & 12.4 \\
LingBot-VA~\cite{li2026causal} & Text & 6.2 & 3.7 & 23.3 & 17.3 & 42.3 & 0.0 & 15.5 \\
Zero-WAM~\cite{zerowam} & Demo & \underline{24.7} & \underline{47.0} & \underline{69.1} & \underline{35.0} & \underline{84.9} & \textbf{9.0} & \underline{45.0} \\
\midrule
\rowcolor{oursrow}
\textbf{\method\ (ours)} & Demo & \textbf{52.0} & \textbf{50.0} & \textbf{78.0} & \textbf{50.0} & \textbf{90.0} & \underline{6.0} & \textbf{54.3} \\
\bottomrule
\end{tabular}%
}
\end{table}

\begin{figure*}[t]
\centering
\includegraphics[width=\linewidth]{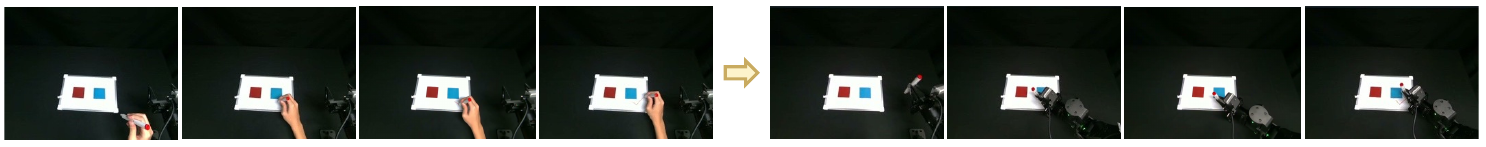}
\caption{\textbf{Real-robot rollout of \method on a whiteboard check-marking task.} Given a single human demonstration that ticks one of the two boxes (left), \method infers the target box from the demonstration alone and draws the check mark on a real robot (right).}
\label{fig:qual}
\end{figure*}

\subsection{Comparisons with Other Methods}
\label{sec:exp_main}

\paragraph{Comparison on \bench.}
As shown in Table~\ref{tab:main}, \method achieves the best success rate on all five axes and raises the average from 51.2\% for Zero-WAM, the only competitive baseline, to 63.2\%.
In-Context-$\pi_0$ and LingBot-VA reach only 2.0\% and 0.8\%, since they select the demonstrated object in only 51.6\% and 60.8\% of the trials, as detailed in Table~\ref{tab:supp_stage} of the Appendix.
Zero-WAM selects it in 99.2\% and grasps it as often as \method, but passes the waypoints in only 60.1\% of the correct grasps, against 77.0\% for \method.
The gap is largest when the demonstration changes the object or the affordance, where the waypoint rate of \method reaches 94.1\% and 76.3\% against 64.3\% and 35.9\%, while the two are on par on the trajectory axis, with 82.0\% against 81.2\%.
The gain on View is only 2.0 points, and placement on the affordance axis is 82.8\%, against 100.0\% for Zero-WAM.
Zero-WAM thus follows a new route when it is the only change, but loses it once the object or grasp point also changes, whereas \method keeps it in both cases.
Plain task success, which drops the waypoint requirement, is on par at 81.6\% and 80.4\%, as reported in the Appendix, so it hides this gap.

\begin{table}[t]
\centering
\caption{\textbf{Zero-shot comparison on IG-10K (C15).}
We report the success rate (\%) on the held-out tasks.
Avg.\ is over all five tasks; Pick Food and Pick Remote, where every method scores 0.0, are omitted.
Bold and underline mark the best and second-best results.}
\label{tab:transfer_ig}
\small
\setlength{\tabcolsep}{3pt}
\resizebox{\linewidth}{!}{%
\begin{tabular}{ll|ccc|c}
\toprule
Methods & Cond. & Fold Box & Pour Kettle & Scan Milk & Avg. $\uparrow$ \\
\midrule
ACT/DINOv2~\cite{act} & Demo & 22.5 & 0.0 & 0.0 & 4.5 \\
\midrule
In-Context-$\pi_0$ & Demo & 5.0 & 0.0 & 0.0 & 1.0 \\
$\pi_{0.5}$~\cite{pi05} & Text & \textbf{57.5} & 2.5 & 0.0 & \textbf{12.0} \\
\midrule
LingBot-VA~\cite{li2026causal} & Text & \underline{55.0} & \underline{5.0} & 0.0 & \textbf{12.0} \\
Zero-WAM~\cite{zerowam} & Demo & 22.5 & \underline{5.0} & 0.0 & 5.5 \\
\midrule
\rowcolor{oursrow}
\textbf{\method\ (ours)} & Demo & 22.5 & \textbf{12.5} & \textbf{2.5} & \underline{7.5} \\
\bottomrule
\end{tabular}%
}
\end{table}

\paragraph{Results on RoboTwin~2.0 and IG-10K.}
As shown in Tables~\ref{tab:transfer_rt} and~\ref{tab:transfer_ig}, the gains of \method carry over to unseen tasks prompted with human videos.
On RoboTwin~2.0, \method raises the average success rate of Zero-WAM, the strongest baseline, from 45.0\% to 54.3\%, and is best on five of the six held-out tasks.
IG-10K is harder, and no method exceeds 12.0\% on average.
\method raises Zero-WAM from 5.5\% to 7.5\%, the highest among demonstration-conditioned methods.
The text-conditioned $\pi_{0.5}$ and LingBot-VA reach 12.0\%, almost entirely from Fold Box, on which they score 57.5\% and 55.0\%, respectively.

\begin{table}[t]
\centering
\caption{\textbf{Real-robot evaluation.}
We report the success rate (\%) over 25 trials per task, colored by the change from Zero-WAM.}
\label{tab:real}
\footnotesize
\setlength{\tabcolsep}{3pt}
\definecolor{rkRely}{HTML}{F28C28}\definecolor{rkDrop}{HTML}{4F7FD9}
\begin{tabularx}{\linewidth}{l|c|Y|Y}
\toprule
\textbf{Task} & \textbf{Train demos} & \textbf{Zero-WAM} & \textbf{\method} \\
\midrule
Push-T              & 50 & \cellcolor{oursrow}28.0 & \cellcolor{rkDrop!12}24.0 \\
Pick-and-place      & 50 & \cellcolor{oursrow}68.0 & \cellcolor{rkRely!12}\textbf{72.0} \\
Check-mark drawing  & 100 & \cellcolor{oursrow}16.0 & \cellcolor{rkRely!30}\textbf{32.0} \\
\bottomrule
\end{tabularx}
\end{table}

\paragraph{Real-robot evaluation.}
We further evaluate \method on a real robot with three tasks: Push-T, pick-and-place and check-mark drawing on a whiteboard.
Both methods are trained on the same real-robot demonstrations and prompted with one human demonstration.
As shown in Table~\ref{tab:real}, \method doubles the success rate on check-mark drawing, from 16.0\% to 32.0\%, as this task is defined mainly by the shape of the demonstrated trajectory.
On Push-T and pick-and-place, the two methods perform comparably, since success there depends mainly on contact control rather than on the demonstration.
Fig.~\ref{fig:qual} shows a rollout of \method on check-mark drawing, where the robot ticks the box that is chosen in the human demonstration.

\subsection{Ablation Study}
\label{sec:exp_ablation}

\begin{table}[t]
\centering
\caption{\textbf{Success rate under a perturbed demonstration.}
We report the success rate (\%) when the correct demonstration is replaced at test time by an unrelated, reversed or shuffled one.
\emph{Kept} is the share (\%) of the success rate that remains under the reversed demonstration, and darker cells mark a larger share lost.}
\label{tab:diag}
\footnotesize
\setlength{\tabcolsep}{4pt}
\definecolor{rkRely}{HTML}{F28C28}
\newcommand{\hc}[2]{\cellcolor{rkRely!#1}#2}
\resizebox{\linewidth}{!}{%
\begin{tabular}{l|c|cccc}
\toprule
\multirow{2}{*}{\textbf{Methods}} & \textbf{Correct} & \multicolumn{4}{c}{\textbf{Perturbed demo $\downarrow$}} \\
\cmidrule(lr){3-6}
 & \textbf{demo $\uparrow$} & \textbf{Unrelated} & \textbf{Reversed} & \textbf{Kept (\%)} & \textbf{Shuffled} \\
\midrule
Zero-WAM~\cite{zerowam} & \cellcolor{oursrow}51.2 & \hc{50}{2.0} & \hc{11}{31.2} & \hc{11}{60.9} & \hc{48}{3.6} \\
\midrule
\method w/o indexing & \cellcolor{oursrow}56.8 & \hc{52}{0.0} & \hc{10}{35.2} & \hc{10}{62.0} & \hc{50}{2.0} \\
\textbf{\method (ours)} & \cellcolor{oursrow}\textbf{63.2} & \hc{52}{\textbf{0.0}} & \hc{36}{\textbf{25.2}} & \hc{36}{\textbf{39.9}} & \hc{50}{\textbf{2.0}} \\
\bottomrule
\end{tabular}%
}
\end{table}

\paragraph{Reliance on the demonstration.}
As shown in Table~\ref{tab:diag}, we replace the demonstration at test time and report the success rate, which a policy that follows its demonstration should lose.
An unrelated or shuffled demonstration drops every model below 4\%, so none solves \bench without it, and \method is not more fragile than Zero-WAM.
Reversing the frames keeps the content of the demonstration and changes only its order.
Zero-WAM nevertheless keeps 60.9\% of its rate, which suggests less reliance on this order, whereas \method keeps 39.9\%, 21.0 points less.

\begin{table}[t]
\centering
\caption{\textbf{Ablation on the components of \method.}
We report the success rate (\%) for \reading (DCA), semantic foresight (SF), the key loss (Key) and the index bias (Idx).
In all ablation tables, colors show the change from the gray row: orange for gains, blue for drops.}
\label{tab:abl_comp}
\footnotesize
\setlength{\tabcolsep}{2.1pt}
\definecolor{rkRely}{HTML}{F28C28}\definecolor{rkDrop}{HTML}{4F7FD9}
\begin{tabularx}{\linewidth}{c|cccc|YYY|YY|Y}
\toprule
 & \multirow{2}{*}{\textbf{DCA}} & \multirow{2}{*}{\textbf{SF}} & \multirow{2}{*}{\textbf{Key}} & \multirow{2}{*}{\textbf{Idx}} & \multicolumn{3}{c|}{\textbf{Following $\uparrow$}} & \multicolumn{2}{c|}{\textbf{Invariance $\uparrow$}} & \multirow{2}{*}{\textbf{Avg. $\uparrow$}} \\
\cmidrule(lr){6-8} \cmidrule(lr){9-10}
 & & & & & \textbf{Object} & \textbf{Traj.} & \textbf{Afford.} & \textbf{View} & \textbf{Env.} & \\
\midrule
(a) & $\times$ & $\times$ & $\times$ & $\times$ & \cellcolor{oursrow}36.0 & \cellcolor{oursrow}78.0 & \cellcolor{oursrow}28.0 & \cellcolor{oursrow}46.0 & \cellcolor{oursrow}68.0 & \cellcolor{oursrow}51.2 \\
\midrule
(b) & \checkmark & $\times$ & $\times$ & $\times$ & \cellcolor{rkRely!24}48.0 & \cellcolor{rkDrop!18}70.0 & \cellcolor{rkRely!12}32.0 & \cellcolor{rkRely!12}50.0 & 68.0 & \cellcolor{rkRely!9}53.6 \\
(c) & $\times$ & \checkmark & $\times$ & $\times$ & \cellcolor{rkRely!18}44.0 & \cellcolor{rkDrop!21}68.0 & 28.0 & \cellcolor{rkRely!18}54.0 & \cellcolor{rkRely!12}72.0 & \cellcolor{rkRely!9}53.2 \\
(d) & \checkmark & \checkmark & $\times$ & $\times$ & \cellcolor{rkRely!44}62.0 & \cellcolor{rkRely!15}84.0 & \cellcolor{rkDrop!12}24.0 & \cellcolor{rkDrop!18}38.0 & \cellcolor{rkRely!18}76.0 & \cellcolor{rkRely!14}56.8 \\
(d$'$) & \checkmark & \checkmark & \checkmark & $\times$ & \cellcolor{rkRely!41}60.0 & \cellcolor{rkRely!15}84.0 & \cellcolor{rkDrop!9}26.0 & \cellcolor{rkDrop!24}34.0 & \cellcolor{rkRely!21}78.0 & \cellcolor{rkRely!14}56.4 \\
\textbf{(e)} & \checkmark & \checkmark & \checkmark & \checkmark & \cellcolor{rkRely!44}\textbf{62.0} & \cellcolor{rkRely!12}\textbf{82.0} & \cellcolor{rkRely!35}\textbf{48.0} & \cellcolor{rkRely!9}\textbf{48.0} & \cellcolor{rkRely!18}\textbf{76.0} & \cellcolor{rkRely!24}\textbf{63.2} \\
\bottomrule
\end{tabularx}
\end{table}

\paragraph{Contribution of each component.}
As shown in Table~\ref{tab:abl_comp}, \reading alone and semantic foresight alone raise the average only from 51.2\% to 53.6\% and 53.2\%, so neither explains the gain on its own.
Combining them lifts Object to 62.0\%, Traj.\ to 84.0\% and the average to 56.8\%, although Afford.\ and View drop to 24.0\% and 38.0\%.
Indexing the demonstration then recovers both, with Afford.\ and View at 48.0\%, and brings the average to 63.2\%, 12.0 points above Zero-WAM in row (a) and 6.4 points above row (d).
With $\mathcal{L}_{\text{key}}$ but no index, row (d$'$) stays at 56.4\%, so the gain comes from the index, not from the key loss.

\begin{table}[t]
\centering
\caption{\textbf{Ablation on what the action reads.}
We report the success rate (\%) when the action reads nothing, the latents $\vZ_D$ or the 32 DINOv2 tokens $\vT_D$, and the last row is the full \method.}
\label{tab:abl_read}
\footnotesize
\setlength{\tabcolsep}{1.7pt}
\definecolor{rkRely}{HTML}{F28C28}\definecolor{rkDrop}{HTML}{4F7FD9}
\begin{tabularx}{\linewidth}{l|c|YYY|YY|Y}
\toprule
\multirow{2}{*}{\textbf{Reads}} & \multirow{2}{*}{\textbf{Tokens}} & \multicolumn{3}{c|}{\textbf{Following $\uparrow$}} & \multicolumn{2}{c|}{\textbf{Invariance $\uparrow$}} & \multirow{2}{*}{\textbf{Avg. $\uparrow$}} \\
\cmidrule(lr){3-5} \cmidrule(lr){6-7}
 & & \textbf{Object} & \textbf{Traj.} & \textbf{Afford.} & \textbf{View} & \textbf{Env.} & \\
\midrule
none & 0 & \cellcolor{oursrow}36.0 & \cellcolor{oursrow}78.0 & \cellcolor{oursrow}28.0 & \cellcolor{oursrow}46.0 & \cellcolor{oursrow}68.0 & \cellcolor{oursrow}51.2 \\
\midrule
$\vZ_D$ & $\sim$4.3k & \cellcolor{rkRely!29}52.0 & \cellcolor{rkDrop!58}42.0 & \cellcolor{rkRely!29}44.0 & \cellcolor{rkDrop!24}34.0 & \cellcolor{rkDrop!9}66.0 & \cellcolor{rkDrop!11}47.6 \\
$\vT_D$ & 32 & \cellcolor{rkRely!24}48.0 & \cellcolor{rkDrop!18}70.0 & \cellcolor{rkRely!12}32.0 & \cellcolor{rkRely!12}50.0 & 68.0 & \cellcolor{rkRely!9}53.6 \\
\textbf{Full (ours)} & \textbf{32} & \cellcolor{rkRely!44}\textbf{62.0} & \cellcolor{rkRely!12}\textbf{82.0} & \cellcolor{rkRely!35}\textbf{48.0} & \cellcolor{rkRely!9}\textbf{48.0} & \cellcolor{rkRely!18}\textbf{76.0} & \cellcolor{rkRely!24}\textbf{63.2} \\
\bottomrule
\end{tabularx}
\end{table}

\paragraph{How should the action read the demonstration?}
A simpler way to give the action a direct view of the demonstration is to let the action tokens attend to the autoencoder latents $\vZ_D$.
As shown in Table~\ref{tab:abl_read}, this raises Object to 52.0\% and Afford.\ to 44.0\%, since the full-resolution latents show which object and which part the demonstration touches, but it lowers Traj.\ from 78.0\% to 42.0\% and View from 46.0\% to 34.0\%, so the average falls to 47.6\%.
These latents describe appearance as seen from the demonstration camera, so a change of view changes what the action reads, and the route, which barely shows in appearance, is lost.
Reading the 32 DINOv2 tokens through the same cross-attention, without foresight or indexing, keeps Traj.\ at 70.0\% and View at 50.0\% and reaches 53.6\% on average with about 134$\times$ fewer tokens, although the latents remain better on Object and Afford.
These tokens also share the space of semantic foresight and can thus be indexed, which closes this gap and brings the full \method to 63.2\% on average.

\begin{table}[t]
\centering
\caption{\textbf{Ablation on the key of the index.}
We report the success rate (\%) when the key is computed at test time from the observed chunk $\vx^{i}$, the predicted chunk $\hat{\vx}^{i+1}$ or the true next chunk $\vx^{i+1}$.}
\label{tab:abl_index}
\footnotesize
\setlength{\tabcolsep}{1.5pt}
\definecolor{rkRely}{HTML}{F28C28}\definecolor{rkDrop}{HTML}{4F7FD9}
\begin{tabularx}{\linewidth}{l|YYY|YY|Y}
\toprule
\multirow{2}{*}{\textbf{Key from}} & \multicolumn{3}{c|}{\textbf{Following $\uparrow$}} & \multicolumn{2}{c|}{\textbf{Invariance $\uparrow$}} & \multirow{2}{*}{\textbf{Avg. $\uparrow$}} \\
\cmidrule(lr){2-4} \cmidrule(lr){5-6}
 & \textbf{Object} & \textbf{Traj.} & \textbf{Afford.} & \textbf{View} & \textbf{Env.} & \\
\midrule
none & \cellcolor{oursrow}62.0 & \cellcolor{oursrow}72.0 & \cellcolor{oursrow}38.0 & \cellcolor{oursrow}40.0 & \cellcolor{oursrow}72.0 & \cellcolor{oursrow}56.8 \\
\midrule
$\vx^{i}$ (obs.) & \cellcolor{rkDrop!9}60.0 & \cellcolor{rkRely!18}80.0 & \cellcolor{rkRely!18}46.0 & \cellcolor{rkRely!9}42.0 & 72.0 & \cellcolor{rkRely!11}60.0 \\
\textbf{$\hat{\vx}^{i+1}$ (pred.)} & \textbf{62.0} & \cellcolor{rkRely!21}\textbf{82.0} & \cellcolor{rkRely!21}\textbf{48.0} & \cellcolor{rkRely!18}\textbf{48.0} & \cellcolor{rkRely!12}\textbf{76.0} & \cellcolor{rkRely!15}\textbf{63.2} \\
\midrule
$\vx^{i+1}$ (oracle) & \cellcolor{rkRely!9}64.0 & \cellcolor{rkDrop!12}68.0 & \cellcolor{rkRely!18}46.0 & \cellcolor{rkRely!15}46.0 & \cellcolor{rkDrop!9}70.0 & \cellcolor{rkRely!9}58.8 \\
\bottomrule
\end{tabularx}
\end{table}

\begin{figure}[t]
\centering
\includegraphics[width=\linewidth]{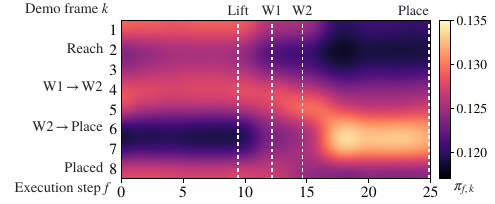}
\caption{\textbf{The index follows the robot's progress on an example rollout.}
We show the index probability $\pi_{f,k}$ at the last read layer, where the uniform value is $0.125$.
Dashed lines mark the measured events of the rollout, and the map is interpolated for display.}
\label{fig:index}
\end{figure}

\paragraph{What should index the demonstration?}
To study which chunk should provide the key of the index, we fix the trained \method and vary only the chunk from which the key is computed at test time.
As shown in Table~\ref{tab:abl_index}, disabling the index decreases the average success rate from 63.2\% to 56.8\%, with a drop of 10.0 points on both Traj.\ and Afford., which supports the contribution of the index.
Using the last observed chunk $\vx^{i}$ as the key, as in methods that look up the current state, recovers part of this gain and achieves 60.0\%.
The predicted chunk $\hat{\vx}^{i+1}$ reaches 63.2\%, on par with the other keys, consistent with a key that points at the segment that the next action must reproduce.
Using the true next chunk $\vx^{i+1}$ instead brings no further gain, which suggests that the index works best when its key agrees with the imagined chunk from which the action is decoded.
The index stays close to uniform and makes small, continuous adjustments to the attention over the demonstration frames, which advance with the robot in Fig.~\ref{fig:index} without any stage label.

\begin{table}[ht]
\centering
\caption{\textbf{Ablation on counterfactual supervision.}
We report the success rate (\%) with the same queries and number of updates.
\emph{Cons.} marks demonstrations that match the object, grasp point and route of the query, and \emph{Group} marks fixed pairs across the queries of a scene.}
\label{tab:abl_pairs}
\footnotesize
\setlength{\tabcolsep}{1.7pt}
\definecolor{rkRely}{HTML}{F28C28}\definecolor{rkDrop}{HTML}{4F7FD9}
\begin{tabularx}{\linewidth}{l|cc|YYY|YY|Y}
\toprule
\multirow{2}{*}{\textbf{Pairs}} & \multirow{2}{*}{\textbf{Cons.}} & \multirow{2}{*}{\textbf{Group}} & \multicolumn{3}{c|}{\textbf{Following $\uparrow$}} & \multicolumn{2}{c|}{\textbf{Invariance $\uparrow$}} & \multirow{2}{*}{\textbf{Avg. $\uparrow$}} \\
\cmidrule(lr){4-6} \cmidrule(lr){7-8}
 & & & \textbf{Object} & \textbf{Traj.} & \textbf{Afford.} & \textbf{View} & \textbf{Env.} & \\
\midrule
Sampled & \checkmark & $\times$ & \cellcolor{oursrow}48.0 & \cellcolor{oursrow}22.0 & \cellcolor{oursrow}40.0 & \cellcolor{oursrow}36.0 & \cellcolor{oursrow}32.0 & \cellcolor{oursrow}35.6 \\
\midrule
\textbf{Fixed (ours)} & \checkmark & \checkmark & \cellcolor{rkRely!27}\textbf{62.0} & \cellcolor{rkRely!60}\textbf{82.0} & \cellcolor{rkRely!18}\textbf{48.0} & \cellcolor{rkRely!24}\textbf{48.0} & \cellcolor{rkRely!55}\textbf{76.0} & \cellcolor{rkRely!47}\textbf{63.2} \\
\bottomrule
\end{tabularx}
\end{table}

\paragraph{Effect of counterfactual supervision.}
Our training queries come in groups of six per scene, which differ in the object, the grasp point or the route.
To test the fixed counterfactual pairs, we instead draw for every query at loading time a demonstration with the same object, grasp point and route.
Both settings use consistent demonstrations, and only the fixed pairs set the queries of one scene against different demonstrations.
As shown in Table~\ref{tab:abl_pairs}, the average then falls from 63.2\% to 35.6\%, most on Traj.\ and Env., from 82.0\% and 76.0\% to only 22.0\% and 32.0\%, respectively.

\section{Conclusion}
\label{sec:conclusion}

We present \method, an in-context WAM whose actions follow the demonstration: \reading lets the action branch read the demonstration, and \foresight uses the model's own prediction to index the frames that it reads.
\method raises the strict success rate on \bench from 51.2\% to 63.2\% and the zero-shot success rate on six unseen RoboTwin~2.0 tasks from 45.0\% to 54.3\%.
More broadly, a demonstration-conditioned policy should be judged by whether its actions follow the demonstration, not only by whether the task succeeds.

{
    \small
    \bibliographystyle{ieeenat_fullname}
    \bibliography{main}
}

\clearpage
\setcounter{page}{1}
\maketitlesupplementary
\appendix
\setcounter{figure}{4}
\setcounter{table}{9}
\setcounter{equation}{0}
\renewcommand{\theequation}{S\arabic{equation}}

\newskip\suppSavedParfill
\suppSavedParfill=\parfillskip
\parfillskip=0pt plus 0.38\linewidth

\noindent We describe the implementation of RoboKata in Sec.~\ref{sec:supp_impl} and present additional experiments and ablation studies in Sec.~\ref{sec:supp_results}. We detail the benchmark and evaluation protocol in Sec.~\ref{sec:supp_bench} and describe the experimental settings for public benchmarks and real-robot evaluations in Sec.~\ref{sec:supp_protocols}. We conclude with qualitative observations and discussion in Sec.~\ref{sec:supp_discussion}.

\section{Implementation details}
\label{sec:supp_impl}

\subsection{Model architecture}
Table~\ref{tab:supp_hparams} summarizes the configuration of \method, which builds on the 30-layer Wan-2.2-TI2V-5B backbone used by Zero-WAM~\cite{wan,zerowam}. The video branch predicts the next observation chunk; the action branch generates the corresponding robot actions. Demo Cross-Attention supplies a direct path from the demonstration to the action tokens, semantic foresight supervises future visual semantics, and Foresight Indexing uses the predicted chunk to bias the direct read. Layers below are indexed from zero.

The video and semantic encoders have separate inputs. For the full method, the video autoencoder receives a $224\times224$ demonstration and a $224\times288$ query image, in height-by-width order. The frozen semantic encoder is DINOv2 ViT-B/14 without register tokens, with $168\times168$ input. Its patch features have 768 dimensions. We divide the demonstration into eight temporal segments, take the middle frame of each segment, and average-pool its patch features into a $2\times2$ spatial grid. Appending an eight-dimensional frame code and a four-dimensional cell code produces 32 tokens of dimension $768+8+4=780$. These tokens are cached once per episode. Demonstrations contain RGB only: no demonstration actions, robot states, task labels or waypoint overlays enter the policy.
The Demo Cross-Attention is inserted at layers 7, 15 and 23. It uses bias-free projections of width 256, four attention heads, and a scalar residual gate initialized at zero. During training, demonstration-token dropout has probability 0.3. The dropout decision is shared by all demonstration tokens within a sample and zeroes both their visual features and positional codes. With bias-free key, value and output projections, dropping the tokens also removes the direct demonstration residual.

\begin{table}[t]
\centering
\caption{\textbf{Hyperparameters of \method.}
We list the values used on \bench, with layers indexed from 0.}
\label{tab:supp_hparams}
\footnotesize
\setlength{\tabcolsep}{3pt}
\begin{tabularx}{\linewidth}{l|X}
\toprule
\textbf{Component} & \textbf{Setting} \\
\midrule
Backbone & Wan-2.2-TI2V-5B, $L = 30$ layers \\
Demonstration encoder $\phi$ & DINOv2 ViT-B/14, $168\times168$, frozen; no register tokens \\
Demonstration tokens & $N_D = 8$ frames $\times$ $G = 4$ cells, 32 tokens of 780 dims \\
\midrule
Read layers $\mathcal{R}$ & $\{7, 15, 23\}$ \\
Cross-attention & bias-free, width 256, 4 heads, gate $g_\ell$ initialized to 0 \\
Token dropout $\rho$ & 0.3 \\
\midrule
Fused layers $\mathcal{M}$ & $\{3, 11, 19, 29\}$ \\
Foresight offsets & $J = 4$, stride $s = 2$, i.e.\ 1, 3, 5 and 7 chunks ahead \\
Keying layers & $\{3, 11, 19\}$, paired with read layers $\{7, 15, 23\}$ \\
Index projection $\mathbf{P}$ & 256 dims, strength $\beta_\ell$ initialized to 0 \\
\midrule
Loss weights & $\lambda_{\text{fore}} = \lambda_{\text{key}} = 0.5$ \\
Denoising steps & 50 for video and 50 for action chunks \\
\bottomrule
\end{tabularx}
\end{table}

\subsection{Semantic targets and indexing}
Semantic foresight fuses layers 3, 11, 19 and 29 and predicts four future offsets, at 1, 3, 5 and 7 chunks, with respective loss weights $w_j=(0.50,0.25,0.15,0.10)$. The fused features pass through a shared 256-dimensional linear bottleneck with GELU, followed by four offset-specific linear projections into the 768-dimensional DINOv2 feature space. The frozen encoder supplies the targets; cosine errors are averaged over valid temporal anchors and spatial cells at each offset. The overall semantic-foresight and key-prediction loss weights are both 0.5.

The read layers require a key before their own computation. Accordingly, keying heads at layers 3, 11 and 19 feed read layers 7, 15 and 23, respectively. Each keying head uses a 256-dimensional hidden layer, GELU, and a projection to the semantic feature dimension. Index matching compares the 768-dimensional visual features; the frame and spatial codes remain available to the direct read. A bias-free projection maps the key and demonstration features to 256 dimensions for cosine matching. A single positive temperature is shared by the three read layers, parameterized in log space, initialized at $\tau_\pi=1$, and clamped in log space to $[-5,5]$. Each indexing strength $\beta_\ell$ starts at zero.

\looseness=-1
Each keying head predicts the pooled DINOv2 features of the same latent frame, using clean video states pooled onto the corresponding spatial cells. Its cosine loss is averaged over valid frame--cell pairs and summed over keying heads. The targets come from recorded external-camera frames during training; at inference, the head reads the predicted video states. Unlike the multi-offset foresight heads, it does not predict an additional future offset. The key is detached before index matching. The key-prediction loss trains the keying heads and their preceding backbone states, while the index projection, temperature and strength learn how the semantic prediction should bias the read. The index is trained without frame correspondences or explicit alignment between the stages of demonstration and query executions.

\subsection{Training split and paired supervision}

\begin{figure}[t]
\centering
\includegraphics[width=\linewidth]{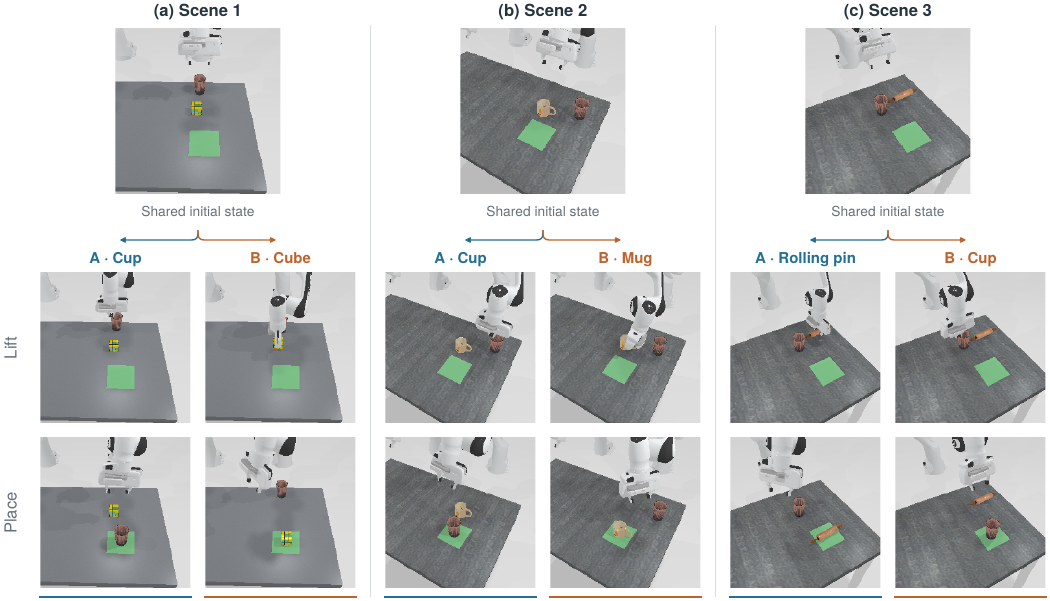}
\caption{\textbf{One initial scene admits different tasks.} Each panel shows a shared initial observation above two task columns. Blue and orange denote Task A and Task B, respectively. Each column progresses from lifting to placement. The two executions start from identical object poses but manipulate different objects. ``Demo-query'' pairs are formed across initial-state families.}
\label{fig:supp_training_family}
\end{figure}

The robot dataset contains 3,000 episodes organized into 500 physical initial-state families. Each family comprises six executions that start from the same scene and robot state but differ in the target object, grasp point, or route. We split the families before constructing demonstration--query pairs, assigning 450 families (2,700 episodes) to training and 50 families to validation. Each query is paired with a demonstration of its intended task from another initial-state family, so object positions differ between the demonstration and the query. Within each family, the same initial query observation therefore admits multiple target executions, and the demonstration specifies which one to reproduce. Invariance pairs instead change the demonstration's viewpoint or table appearance while preserving the target execution.
Fig.~\ref{fig:supp_training_family} illustrates three families with two tasks each.

\noindent \textbf{Pair construction and controlled comparison.}
The main-method pairing plan contains 21,860 directed training pairs and 260 validation pairs. Both roles in each pair belong to the same data split but different initial-state families. The validation split retains all 300 recordings; only recordings with an eligible same-task partner contribute to validation pairs. For the pairing ablation, both conditions retain the same 2,700 training queries, including all six alternative executions per family. The \emph{fixed} condition uses the preconstructed counterfactual pairs, whereas the \emph{sampled} condition draws a demonstration at loading time from an eligible recording with the same task identifier, matching the query's target object, grasp point, and route. Both conditions use task-consistent demonstrations from other training families and match the total pairs and optimizer updates. This comparison tests fixed pair construction against online resampling under the same task-consistency constraints; both conditions preserve the intended task rather than introducing demonstrations of unrelated tasks. 

\begin{table}[t]
\centering\footnotesize
\caption{\textbf{Shared optimization recipe on \bench.} Architecture-matched comparisons use the same settings and the final checkpoint; only the designated ablation variable changes.}
\label{tab:supp_optimization}
\setlength{\tabcolsep}{3pt}
\begin{tabularx}{\linewidth}{l|X}
\toprule
Setting & Value \\
\midrule
Optimizer & AdamW \\
Adam moments & $\beta_1=0.9$, $\beta_2=0.95$ \\
Weight decay & 0.01 \\
Gradient clipping & Global norm 1.0 \\
Learning rate & $10^{-5}\rightarrow10^{-6}$ \\
Schedule & 100-update linear warmup; 6,500-update cosine decay \\
Global batch & 64 \\
Batch implementation & 4 GPUs $\times$ 16 samples; no accumulation \\
Training budget & 20 epochs, 330 updates per epoch, 6,600 updates total \\
Checkpoint & Final epoch \\
Precision & BF16 mixed precision \\
LoRA & Rank 106, $\alpha=212$ \\

Training / validation pairs & 21,860 / 260 \\
Sampled pair slots / epoch & 21,120 (330 full batches) \\
Sampled pair slots / run & 422,400 (20 epochs) \\
\bottomrule
\end{tabularx}
\end{table}

\noindent \textbf{Optimization and batching.}
\looseness=-1
All controlled comparisons follow the optimization recipe in Table~\ref{tab:supp_optimization}. Models are initialized from the same Zero-WAM foundation checkpoint, trained independently for 20 epochs, and evaluated at the final checkpoint. We use LoRA with rank 106 and scaling parameter 212. The state and action adaptation modules and the components introduced by each variant are trainable, while DINOv2 remains frozen. Within architecture-matched comparisons, we hold the initialization, query split, optimizer, batch size, and update budget fixed, varying only the designated component, demonstration representation, or pairing rule.
We bucket training pairs by their encoded query and demonstration lengths to avoid temporal padding within local batches. Each epoch shuffles pairs within buckets, forms complete local batches of 16, and distributes the shuffled batches evenly across four ranks, omitting incomplete batches and excess batches that prevent an even allocation. The resulting global batch size is 64, yielding 330 optimizer updates and 21,120 pair presentations per epoch. The 20-epoch budget thus comprises 6,600 updates and 422,400 pair presentations, including reuse across epochs. The learning-rate schedule spans the full budget, with 100 warmup updates followed by 6,500 cosine-decay updates. Across controlled comparisons, the global batch size and total number of optimizer updates remain unchanged.

\begin{table*}[!t]
\centering
\caption{\textbf{Stage-wise success over all five axes of \bench.}
We report the success rate (\%) of each stage, conditioned on the success of all previous stages, computed from counts pooled over three seeds. Parentheses show successful trials over trials reaching the stage, expressed as mean counts per seed by dividing the pooled numerator and denominator by three.}
\label{tab:supp_stage}
\small
\setlength{\tabcolsep}{5pt}
\newcommand{\cnt}[1]{\,{\scriptsize\color{black!60}(#1)}}
\begin{tabular}{l|cccc|c}
\toprule
\textbf{Methods} & \textbf{Select $\uparrow$} & \textbf{Grasp $\uparrow$} & \textbf{Waypoint $\uparrow$} & \textbf{Place $\uparrow$} & \textbf{SR $\uparrow$} \\
\midrule
In-Context-$\pi_0$ & 51.6\cnt{129/250} & 30.2\cnt{39/129} & 12.8\cnt{5/39} & 100.0\cnt{5/5} & 2.0\cnt{5/250} \\
LingBot-VA~\cite{li2026causal} & 60.8\cnt{152/250} & 55.3\cnt{84/152} & 2.4\cnt{2/84} & 100.0\cnt{2/2} & 0.8\cnt{2/250} \\
Zero-WAM~\cite{zerowam} & 99.2\cnt{248/250} & 85.9\cnt{213/248} & 60.1\cnt{128/213} & 100.0\cnt{128/128} & 51.2\cnt{128/250} \\
\midrule
\rowcolor{oursrow}
\textbf{\method (ours)} & 99.6\cnt{249/250} & 85.5\cnt{213/249} & 77.0\cnt{164/213} & 96.3\cnt{158/164} & \textbf{63.2}\cnt{158/250} \\
\bottomrule
\end{tabular}
\end{table*}

\subsection{Additional baseline details}

\noindent \textbf{Baseline conditioning.}
\looseness=-1
On \bench, In-Context-$\pi_0$ receives a temporally segmented robot demonstration through a demonstration adapter. Demonstration-conditioned LingBot-VA receives the same RGB task evidence, represented by 128 tokens, without a text instruction. Zero-WAM retains its original video-mediated conditioning, in which the demonstration conditions video prediction and the action branch reads the predicted video. The world-model comparisons use the same demonstration--query split, and all methods are evaluated on the same benchmark cases with the same scoring criteria. On the public benchmarks, text-conditioned baselines receive the task instruction or the human video's caption, following the corresponding evaluation protocol. OSVI-WM~\cite{osviwm} is trained from scratch and predicts end-effector position and gripper state, without predicting end-effector orientation as part of the action output.

\noindent \textbf{Inference and control.}
Zero-WAM and the RoboKata variants use 50 denoising steps for both video and action generation, a guidance scale of 1, and flow-matching timestep shifts of 5 for video and 1 for actions. Each video latent frame corresponds to 16 actions, or 0.32\,s at 50\,Hz. The first prediction executes 16 actions, and subsequent predictions execute 32 actions at 50\,Hz. We retain one RGB observation every four actions and condition the next prediction on the observed images and executed actions.
In-Context-$\pi_0$ uses 10 action-denoising steps and executes 50 actions per prediction at 50\,Hz. Its demonstration is sampled at 5\,Hz and processed by the segmented-demo adapter. LingBot-VA uses demonstration images of $224\times224$ pixels and query images of $224\times288$ pixels. Each baseline retains its respective temporal interface under the shared evaluation protocol.

\noindent \textbf{RoboKata inference overhead.}
The demonstration's video latents and DINOv2 tokens are encoded once per episode. Demo Cross-Attention reads 32 cached demonstration tokens through three cross-attention blocks. Foresight Indexing reuses the video branch's final cache-writing pass to compute the keys and frame-index probabilities, which bias the subsequent action cross-attention. Relative to DCA+SF, it adds the keying heads and similarity-based indexing but requires no additional backbone pass or per-chunk demonstration encoding. The multi-offset semantic foresight heads replace the original latent IFP modules during training and are discarded at inference.

\section{More experiments and analysis}
\label{sec:supp_results}

\subsection{Where task execution fails}

\noindent \textbf{Stage-wise failure analysis.}
Table~\ref{tab:supp_stage} decomposes execution into four stages: selecting the demonstrated object, grasping it correctly, passing the demonstrated waypoints in order, and placing it stably. Each rate is conditioned on success at all preceding stages. In-Context-$\pi_0$ and LingBot-VA select the correct object in 51.6\% and 60.8\% of trials, respectively, and correctly grasp it in only 30.2\% and 55.3\% of those trials. Few executions therefore reach waypoint evaluation, where their conditional success rates are 12.8\% and 2.4\%.
Zero-WAM and \method select the target in almost every trial and achieve similar conditional grasp rates of 85.9\% and 85.5\%, respectively. The main gap emerges after grasping: \method passes the demonstrated waypoints in 77.0\% of eligible trials, compared with 60.1\% for Zero-WAM. This improvement raises strict success from 51.2\% to 63.2\%, despite a remaining placement failure rate of 3.7\% for \method. 

\noindent \textbf{Task success versus strict success.}
Table~\ref{tab:task_sr} evaluates the same executions under both criteria. Task success requires selecting the demonstrated object, using the demonstrated grasp, and placing the object stably; strict success additionally requires passing the demonstrated waypoints in order. Zero-WAM and \method achieve comparable task success rates of 81.6\% and 80.4\%, yet differ by 12.0 percentage points in strict success. Adding the waypoint requirement reduces success by 30.4 points for Zero-WAM, compared with 17.2 points for \method. The distinction is also evident for LingBot-VA on the trajectory axis: it completes 60.0\% of tasks, but no execution satisfies the demonstrated waypoint sequence. Task completion alone therefore obscures differences in route following that are captured by the strict demonstration-following criterion.

\begin{table}[t]
\centering
\caption{\textbf{Task success versus strict success on \bench.}
We report two success rates (\%) on the same rollouts.
\emph{Task} counts a trial in which the robot selects the demonstrated object, grasps it correctly and places it stably, whatever its route.
\emph{Strict} further requires passing through the waypoints of the demonstrated trajectory in order.
Boldface separately marks the best Task rate and the best Strict rate within each evaluation column.}
\label{tab:task_sr}
\footnotesize
\setlength{\tabcolsep}{1.4pt}
\definecolor{rkDrop}{HTML}{4F7FD9}
\begin{tabularx}{\linewidth}{@{}l c YYY YY Y@{}}
\toprule
\multirow{2}{*}{\textbf{Methods}} & \multirow{2}{*}{\textbf{SR}} & \multicolumn{3}{c}{\textbf{Following $\uparrow$}} & \multicolumn{2}{c}{\textbf{Invariance $\uparrow$}} & \multirow{2}{*}{\textbf{Avg $\uparrow$}} \\
\cmidrule(lr){3-5} \cmidrule(lr){6-7}
 & & \textbf{Obj.} & \textbf{Traj.} & \textbf{Aff.} & \textbf{View} & \textbf{Env.} & \\
\midrule
\multirow{2}{*}{In-Context-$\pi_0$} & Task & \cellcolor{oursrow}0.0 & \cellcolor{oursrow}26.0 & \cellcolor{oursrow}0.0 & \cellcolor{oursrow}4.0 & \cellcolor{oursrow}8.0 & \cellcolor{oursrow}7.6 \\
 & Strict & 0.0 & 6.0 & 0.0 & 2.0 & 2.0 & 2.0 \\
\midrule
\multirow{2}{*}{LingBot-VA} & Task & \cellcolor{oursrow}8.0 & \cellcolor{oursrow}60.0 & \cellcolor{oursrow}2.0 & \cellcolor{oursrow}36.0 & \cellcolor{oursrow}40.0 & \cellcolor{oursrow}29.2 \\
 & Strict & 4.0 & 0.0 & 0.0 & 0.0 & 0.0 & 0.8 \\
\midrule
\multirow{2}{*}{Zero-WAM} & Task & \cellcolor{oursrow}56.0 & \cellcolor{oursrow}90.0 & \cellcolor{oursrow}\textbf{78.0} & \cellcolor{oursrow}90.0 & \cellcolor{oursrow}\textbf{94.0} & \cellcolor{oursrow}\textbf{81.6} \\
 & Strict & 36.0 & 78.0 & 28.0 & 46.0 & 68.0 & 51.2 \\
\midrule
\multirow{2}{*}{\textbf{\method}} & Task & \cellcolor{oursrow}\textbf{62.0} & \cellcolor{oursrow}\textbf{100.0} & \cellcolor{oursrow}58.0 & \cellcolor{oursrow}\textbf{96.0} & \cellcolor{oursrow}86.0 & \cellcolor{oursrow}80.4 \\
 & Strict & \textbf{62.0} & \textbf{82.0} & \textbf{48.0} & \textbf{48.0} & \textbf{76.0} & \textbf{63.2} \\
\bottomrule
\end{tabularx}
\end{table}

\subsection{Cross-embodiment adaptation}
Table~\ref{tab:abl_emb} evaluates demonstrations from Franka or ALOHA while keeping the query robot fixed to Franka. Starting from the final RoboKata checkpoint, we continue training on 6,000 ALOHA-to-Franka demonstration--query pairs for 10 epochs, using an effective batch size of 64 with two gradient-accumulation steps.
This stage uses only cross-embodiment pairs. Before adaptation, the model achieves 63.2\% strict success with Franka demonstrations but 0.0\% with ALOHA demonstrations. Adaptation raises ALOHA-conditioned success to 22.4\%, while Franka-conditioned success drops to 34.0\%. Under this training protocol, cross-embodiment adaptation therefore improves performance on the new demonstration embodiment at the cost of reduced performance on the original embodiment.

\begin{table}[!t]
\centering
\caption{\textbf{Cross-embodiment adaptation.}
We report average strict success rates (\%) on \bench over 250 evaluation cases per seed and three seeds. Queries use Franka throughout; demonstrations come from Franka (same robot) or ALOHA (other robot). The first row is the final RoboKata model trained on same-embodiment pairs. The second continues training for 10 epochs using only ALOHA-to-Franka pairs. Parentheses show percentage-point changes from the first row; orange and blue indicate gains and drops in strict success, respectively.}
\label{tab:abl_emb}
\footnotesize
\setlength{\tabcolsep}{3pt}
\definecolor{rkRely}{HTML}{F28C28}\definecolor{rkDrop}{HTML}{4F7FD9}
\newcommand{\hd}[1]{\,{\scriptsize\color{black!65}(#1)}}
\begin{tabularx}{\linewidth}{l|YY}
\toprule
\multirow{2}{*}{\textbf{Model}} & \multicolumn{2}{c}{\textbf{Demonstration from $\uparrow$}} \\
\cmidrule(lr){2-3}
 & \textbf{Same robot} & \textbf{Other robot} \\
\midrule
\method (final) & \cellcolor{oursrow}63.2 & \cellcolor{oursrow}0.0 \\
\midrule
+ Cross-emb.\ fine-tuning & \cellcolor{rkDrop!40}34.0\hd{$-$29.2} & \cellcolor{rkRely!35}22.4\hd{$+$22.4} \\
\bottomrule
\end{tabularx}
\end{table}

\subsection{Additional analyses}

\noindent \textbf{Demonstration interventions.}
The diagnostic in Table~5 of the main paper holds the model and query scene fixed while perturbing the demonstration. The unrelated condition substitutes a demonstration of another task; the reversed and shuffled conditions reverse or randomly permute the original demonstration frames, respectively. All conditions are scored against the original query task using the strict success criterion. Let $s_0$ denote success with the original demonstration and $s_{\rm rev}$ success with its reversed version. The relative success rate under reversal, reported as \emph{Kept} for consistency with the main paper, is
\begin{equation}
\mathrm{Kept}=100\frac{s_{\rm rev}}{s_0}.
\end{equation}
Thus, the intervention columns report absolute success rates, whereas \emph{Kept} is their ratio to the original success rate for $s_0>0$. It does not measure the fraction of originally successful trials that remain successful after reversal.

\noindent \textbf{Component controls.}
Table~6 in the main paper separates the contributions of Demo Cross-Attention (DCA), semantic foresight (SF), and Foresight Indexing (FI). DCA alone and SF alone achieve strict success rates of 53.6\% and 53.2\%, respectively, compared with 51.2\% for Zero-WAM. Combining DCA and SF raises success to 56.8\%, and the full model reaches 63.2\%. To distinguish the effect of key supervision from that of indexing, the key-loss-only control retains the keying heads and their supervision but fixes the index-bias strength $\beta_\ell=0$ throughout training. This control achieves 56.4\%, indicating that the auxiliary key-prediction objective alone does not account for the full model's improvement in strict success.

\begin{figure*}[t]
\centering\includegraphics[width=\textwidth]{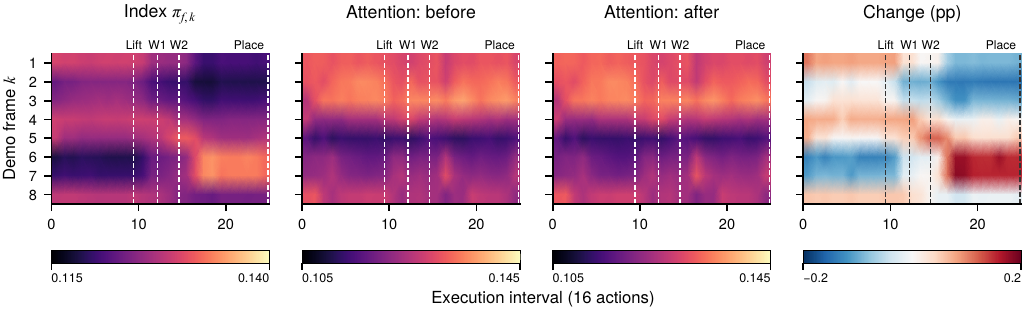}
\caption{\textbf{The index softly redistributes action-to-demo attention.} One hammer execution from the diagnostic checkpoint at read layer 23. Left: the frame index. Middle: attention mass before and after the bias, computed from identical content logits and shown on the same scale. Right: their difference in percentage points (pp). Attention sums the four spatial tokens of each frame and averages heads, action-token reads and denoising steps. The horizontal axis counts 16-action intervals (0.32\,s each at 50\,Hz), rather than prediction calls; subsequent 32-action predictions span two such intervals. Dashed lines mark measured lift, waypoint and placement events. Color scales are restricted to show small changes; linear color interpolation is used only for display.}
\label{fig:supp_attention_effect}
\end{figure*}

\begin{figure*}[t]
\centering\includegraphics[width=\textwidth]{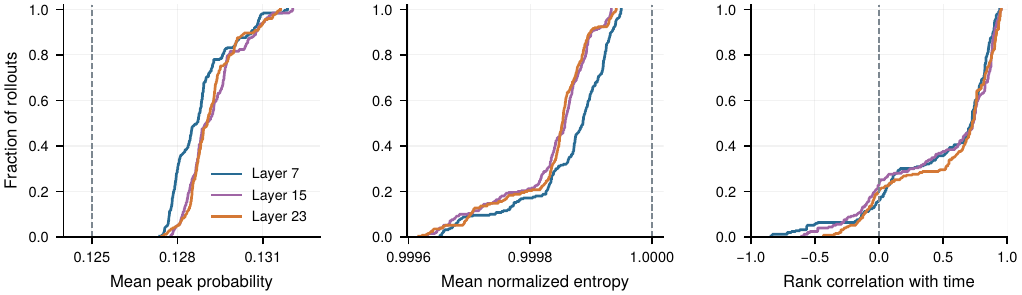}
\caption{\textbf{Index behavior across 250 rollouts.} Empirical cumulative distributions of per-rollout mean peak probability, mean normalized entropy, and temporal rank correlation of the most probable demonstration frame. All five axes contribute 50 cases, including failures. Dashed lines indicate uniform peak probability (0.125), maximum entropy (1), and zero rank correlation. Each rollout has equal weight. The correlation panel contains 249 valid cases for layer 7 and all 250 cases for layers 15 and 23; one constant sequence is excluded.}
\label{fig:supp_index_distribution}
\end{figure*}

\noindent \textbf{Demonstration representation.}
Table~7 in the main paper compares the representations read by the action branch. The latent-read and DINOv2-read variants use the same read layers and gating mechanism, with neither SF nor FI enabled. They differ in whether the demonstration tokens are derived from the video autoencoder or the frozen DINOv2 encoder. The DINOv2-read variant is therefore identical to the DCA-only configuration in Table~6; the full-model row additionally includes SF and FI.

For the latent-read variant, the demonstration latents
$Z_D\in\mathbb{R}^{C_z\times T_z\times H_z\times W_z}$
are processed by the video branch's input patch embedding, before any backbone block. Each $(1,2,2)$ latent patch produces one token, giving
\begin{equation}
N_Z =
T_z
\left\lfloor \frac{H_z}{2} \right\rfloor
\left\lfloor \frac{W_z}{2} \right\rfloor
\end{equation}
demonstration tokens. We retain all valid temporal and spatial patches, without the eight-frame sampling or $2\times2$ spatial pooling used by DCA. The token count thus varies with the encoded demonstration length. The DINOv2-read variant instead provides exactly 32 tokens, each comprising a 768-dimensional visual feature and 12 dimensions of frame and spatial-cell codes.
Both variants use bias-free key and value projections to a width of 256 with four attention heads. The action queries are layer-normalized and projected to the same width, and the attention output is projected back to the action width through a gated residual. The comparison holds the read mechanism fixed but evaluates the representation pipelines as a whole: feature source, token count, temporal--spatial sampling, and positional representation are not all matched. It therefore does not isolate the effect of the visual encoder alone.

\noindent \textbf{Index-key interventions.}
Table~8 of the main paper evaluates a single final checkpoint while varying the source of the indexing key. The no-index condition disables the attention bias by setting $\beta_\ell=0$ at inference. The observed and predicted conditions compute keys from the last observed chunk and the model's predicted next video chunk, respectively. In all conditions, the action branch continues to read the model's predicted video; the intervention affects only the indexing path.
For \emph{Oracle}, the key is computed from a prerecorded expert execution with the same query initial state. Expert frames are selected according to the policy's elapsed simulation time, using four future RGB samples at 80\,ms intervals for the first chunk and eight for subsequent chunks. Requests beyond the recording reuse its final frame. This condition provides an expert-timeline reference, rather than the true future from the policy's current state, since the policy may diverge from the expert trajectory.

\subsection{Index distributions and attention effects}
\label{sec:supp_index_analysis}

We analyze index traces from a separate diagnostic checkpoint over 250 rollouts under BF16 inference, with 50 cases per evaluation axis. Fig.~\ref{fig:supp_index_distribution} summarizes the index distributions across all rollouts. Fig.~\ref{fig:supp_attention_effect} and Table~\ref{tab:supp_bias} provide detailed attention diagnostics for the hammer example shown in Fig.~4 of the main paper. The detailed attention analysis is limited to this example, and the distributional results describe this diagnostic checkpoint rather than establishing the behavior of the final evaluation checkpoint.

\begin{table}[ht]
\centering\footnotesize
\caption{\textbf{Magnitude of the index bias on the illustrated rollout.} Mean logit-bias range and query--key logit standard deviation, their ratio, and the maximum absolute change in frame attention mass, measured in percentage points for the displayed rollout.}
\label{tab:supp_bias}
\setlength{\tabcolsep}{4pt}
\begin{tabular}{ccccc}
\toprule
Layer & Bias range & QK std. & Ratio & Max. change \\
\midrule
7 & 0.0161 & 0.1590 & 0.101 & 0.188 \\
15 & 0.0190 & 0.1884 & 0.101 & 0.209 \\
23 & 0.0191 & 0.2124 & 0.090 & 0.180 \\
\bottomrule
\end{tabular}
\end{table}

\noindent \textbf{Effect on attention.}
The index contributes an additive bias $\beta_\ell\log\pi_{f,k}$ to the content-based query--key logits. To isolate its immediate effect, we compare attention with and without this bias while holding the query--key logits fixed. We sum attention over the four spatial tokens of each demonstration frame and average over action-token reads, four attention heads, and 50 denoising steps within each displayed 16-action interval. At layers 7, 15, and 23, the bias range is approximately one tenth of the query--key logit standard deviation in Table~\ref{tab:supp_bias}. The largest absolute changes in the displayed frame attention mass are only 0.188, 0.209, and 0.180 percentage points, respectively. These changes are temporally structured: early demonstration frames gain mass early in execution, whereas later frames gain mass after the waypoints. In this example, indexing introduces a soft temporal preference while preserving broad attention across the frames of the demonstration video.

\noindent \textbf{Index concentration and temporal progression.}
For each rollout and read layer, we compute the mean peak index probability, the mean normalized entropy $H(\pi)/\log 8$, and Spearman's correlation between execution interval and the most preferred frame $\arg\max_k\pi_{f,k}$. We first average peak probability and entropy within each rollout so that short and long executions receive equal weight. Across the 250 rollouts, mean peak probabilities are 0.1288, 0.1292, and 0.1292 at layers 7, 15, and 23, respectively, close to the uniform value of 0.125. The corresponding normalized entropies are 0.99986, 0.99983, and 0.99983. Nevertheless, median temporal rank correlations are 0.721, 0.732, and 0.727, indicating that the preferred frame tends to advance with execution despite the small probability differences. One rollout has a constant preferred frame at layer 7 and is excluded from that layer's correlation distribution because its correlation is undefined. Fig.~\ref{fig:supp_index_distribution} reports the full distributions.
For this diagnostic checkpoint, the index acts as a weak, temporally structured attention bias rather than a concentrated frame selector. They do not establish that the illustrated execution depends on this bias: the hammer rollout also succeeds when the index is disabled, reversed, or shuffled. The aggregate effect on strict success is evaluated separately in Table~8 of the main manuscript.

\begin{figure*}[t]
\centering\includegraphics[width=0.9\textwidth]{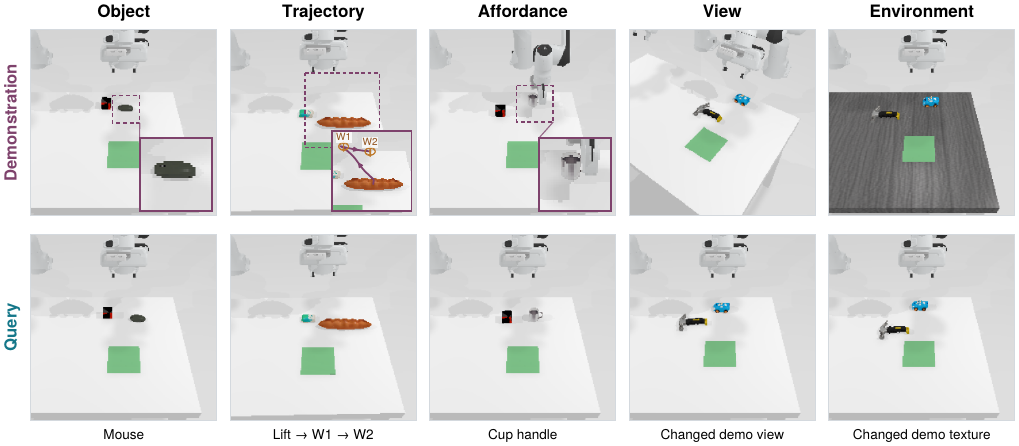}
\caption{\textbf{Five axes of demonstration use.} Each column shows an actual demonstration--query pair from distinct physical initial states. Main panels retain the complete camera image. Every query shows its initial observation without overlays. Demonstrations also show initial observations, except for the affordance example, which shows the demonstrated grasp. Lower-right insets appear only on the object, trajectory and affordance demonstrations. The white-table trajectory inset shows the measured object path from lift through the last waypoint, with directional arrows and 2\,cm waypoint spheres; the subsequent placement segment is omitted. Queries retain the reference appearance in the last two columns. Insets and overlays serve only to illustrate the task conditions and are never provided as policy inputs.}
\label{fig:supp_eval_pairs}
\end{figure*}

\section{Benchmark and evaluation protocol}
\label{sec:supp_bench}

\subsection{Task conditions and held-out variation}

\looseness=-1
\bench contains two candidate objects in each query scene. The demonstration specifies the target object, grasp region, ordered route, and final placement. The five evaluation axes distinguish changes that the policy should follow from appearance changes to which it should remain invariant. \emph{Object}, \emph{Trajectory}, and \emph{Affordance} vary the demonstrated object choice, waypoint sequence, and grasp region, respectively. \emph{View} and \emph{Environment} preserve the task and query scene while changing the demonstration's camera pose or table appearance. Fig.~\ref{fig:supp_eval_pairs} shows representative demonstration--query pairs, and Table~\ref{tab:supp_tasks} lists the target objects, demonstrated grasp regions, and waypoint counts for all evaluation conditions.

\begin{table}[t]
\centering
\caption{\textbf{Task conditions of \bench.}
We list the target object, the demonstrated grasp and the number of waypoints of every task condition.
The view and environment axes, abbreviated as Env., share their five tasks and the same 50 query episodes.}
\label{tab:supp_tasks}
\footnotesize
\setlength{\tabcolsep}{3pt}
\begin{tabularx}{\linewidth}{l|l|X|c}
\toprule
\textbf{Axis} & \textbf{Object} & \textbf{Demonstrated grasp} & \textbf{Way.} \\
\midrule
Object & Mouse & body & 1 \\
Object & Soap & body & 1 \\
Object & Card box & body & 1 \\
Object & Tea box & body & 1 \\
Object & Alarm clock & body & 1 \\
\midrule
Trajectory & Toy car & upper body & 3 \\
Trajectory & Metal cup & upper body & 3 \\
Trajectory & Rubik's cube & opposite sides from the top & 1 \\
Trajectory & Claw hammer & middle of the handle & 2 \\
Trajectory & Baguette & middle & 2 \\
\midrule
Affordance & Mug & outer wall at the rim & 1 \\
Affordance & Ceramic cup & outer wall at the rim & 1 \\
Affordance & Metal cup & handle & 1 \\
Affordance & Claw hammer & head & 2 \\
Affordance & Remote control & one registered end & 1 \\
\midrule
View / Env. & Toy car & upper body & 3 \\
View / Env. & Metal cup & upper body & 1 \\
View / Env. & Rubik's cube & opposite sides from the top & 1 \\
View / Env. & Claw hammer & middle of the handle & 2 \\
View / Env. & Baguette & middle & 2 \\
\bottomrule
\end{tabularx}
\end{table}

\noindent \textbf{Task and appearance variation.}
The trajectory axis uses newly sampled routes with five seen objects: a toy car, metal cup, Rubik's cube, claw hammer, and baguette. Each route contains one to three ordered waypoints. The view axis changes the demonstration camera pose by up to $34.8^\circ$ in azimuth, $7.7^\circ$ in elevation, and 0.10\,m in distance, while keeping camera intrinsics fixed. The environment axis replaces the demonstration's table texture with an unseen material while preserving the objects, motion, lighting, and physics. Queries retain the reference appearance in both axes, isolating robustness to visual changes in the demonstration while holding the query appearance fixed.

\noindent \textbf{Evaluation split.}
Each axis contains five tasks with 10 query episodes per task, giving 250 demonstration--query cases evaluated under three seeds. The view and environment axes share the same five tasks and 50 query episodes, so the benchmark contains 200 distinct query episodes. Demonstrations and queries begin from different physical initial states. All test recordings are constructed separately from the training and validation families in Sec.~\ref{sec:supp_impl}, with no recording overlap and no shared initial-state families across these splits. The evaluation set is fixed across methods.

\subsection{Simulation and rollout protocol}

\noindent \textbf{Simulation setup.}
\looseness=-1
The benchmark is implemented as a custom RoboTwin~2.0 task in SAPIEN~\cite{robotwin2}, using a seven-joint Franka Panda arm with a parallel gripper. Physics and scoring run at 250\,Hz, while observations and actions are recorded at 50\,Hz. External and wrist cameras capture $224\times224$ RGB images, with camera parameters fixed across methods for each evaluation case. For Zero-WAM and the RoboKata variants, the external-camera query is resized to $224\times288$ and the RGB demonstration to $224\times224$ (height by width). The camera capture resolution and the model input resolution therefore refer to distinct stages of image processing.

\noindent \textbf{Evaluation and aggregation.}
All methods are evaluated on the same 250 cases under three random seeds, yielding 750 trials per method. We report mean success across seeds. These aggregate means alone do not quantify seed-to-seed variability, so small differences should be interpreted descriptively. Since each task and axis contains the same number of cases, this also equals the macro-average across tasks and axes. For the stage-wise analysis in Table~\ref{tab:supp_stage}, we pool the nested stage counts across seeds and compute each conditional rate as the number of trials passing a stage divided by the number passing all preceding stages. These rates therefore account for differences in the number of trials reaching each stage. Parenthesized counts in the table are mean counts per seed, obtained by dividing the pooled counts by three; this scaling does not change the reported ratios. All methods use checkpoints fixed before evaluation.

\noindent \textbf{Rollout limits and termination.}
Each rollout allows up to 24\,s of policy-controlled simulation, corresponding to 1,200 actions at 50\,Hz; model inference time is excluded. At action-chunk boundaries, a rollout terminates if the target has been held and subsequently rests within 3\,mm of the tabletop, the gripper is open, and the target has moved less than 1\,mm over the preceding second. If the time limit is reached, the final robot command is held for one additional second before scoring. These limits and termination criteria are shared across methods, and each trial is scored using the recorded execution under the stage definitions below.

\begin{figure*}[t]
\centering\includegraphics[width=0.9\textwidth]{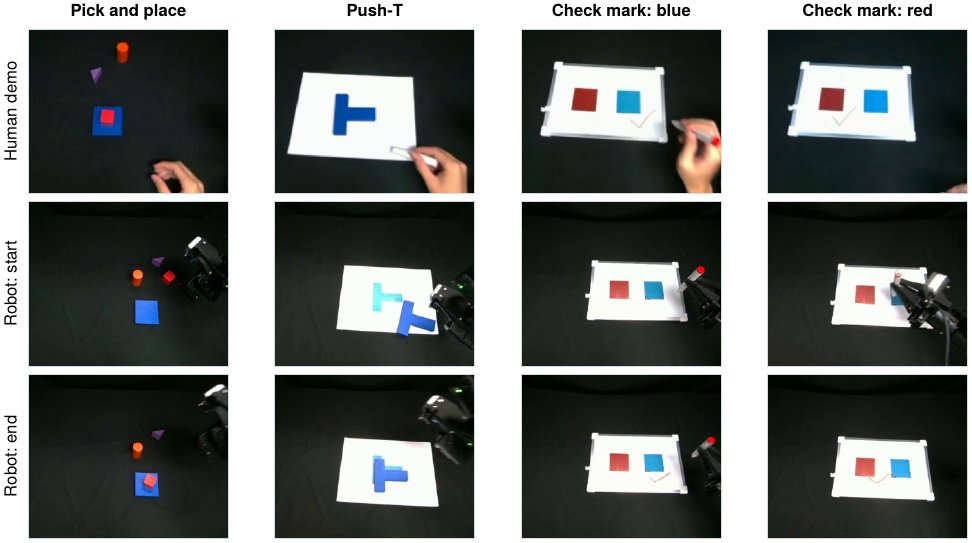}
\caption{\textbf{Human demonstrations guide real-robot executions.} Columns show pick-and-place, Push-T, and check-mark drawing at the lower right of two different colored boxes. The top row shows the human demonstration's outcome; the lower rows show the robot's initial and final observations. The initial arrangements differ between the human and robot recordings.}
\label{fig:supp_real}
\end{figure*}

\subsection{Stage definitions and strict success}

We evaluate four stages: correct object selection ($S$), correct grasp ($G$), ordered waypoint completion ($W$), and stable placement ($P$). The stage-wise rates in Table~\ref{tab:supp_stage} are conditioned on success at all preceding stages:
\begin{align}
s_{\rm sel} &= \Pr(S), &
s_{\rm grasp} &= \Pr(G\mid S), \nonumber\\
s_{\rm way} &= \Pr(W\mid S,G), &
s_{\rm place} &= \Pr(P\mid S,G,W).
\end{align}
Strict success requires all four stages:
\begin{equation}
\mathrm{SR}
= \Pr(S\cap G\cap W\cap P)
= s_{\rm sel}\,s_{\rm grasp}\,s_{\rm way}\,s_{\rm place}.
\end{equation}
The equality holds for the unrounded rates expressed as fractions; results are reported as percentages. A rollout may contain multiple grasp attempts, but the successful grasp, waypoint sequence, and release must belong to one continuous execution. The waypoint requirement applies to all five evaluation axes, including View and Environment.

\begin{table}[t]
\centering
\caption{\textbf{Stage-wise scoring criteria on \bench.}
Strict success requires all four stages in a continuous execution. Stage-wise rates are conditional on all preceding stages. All methods use identical spatial and temporal scoring thresholds.}
\label{tab:supp_criteria}
\footnotesize
\setlength{\tabcolsep}{3pt}
\begin{tabularx}{\linewidth}{l|X}
\toprule
\textbf{Stage} & \textbf{Criterion} \\
\midrule
Selection &
At least one grasp attempt targets the demonstrated object; lifting is not required. \\
\midrule
Grasp &
The closed gripper alone holds the object more than 10\,mm above the table for at least 200\,ms, with both fingers contacting the demonstrated grasp region. \\
\midrule
Waypoints &
During the same valid hold, the object's origin enters a 2\,cm-radius sphere around each waypoint for at least 20\,ms, in the demonstrated order. \\
\midrule
Placement &
The object is released onto the table. During the final second, its bottom center remains within 2\,cm of the target along each horizontal axis, with the gripper open and less than 1\,mm of object motion. \\
\bottomrule
\end{tabularx}
\end{table}

\noindent \textbf{Selection and grasp.}
A grasp attempt corresponds to a gripper-closing interval. We identify the selected object from stable lifting or finger contact sustained for at least 20\,ms. If neither occurs, selection is assigned only when the object's bounding box lies within 40\,mm of the tool center and is at least 10\,mm closer than the other object's bounding box. This separates object choice from grasp execution: an attempt directed at the correct object can pass selection even if lifting fails. For grasp evaluation, functional regions such as a cup handle, cup rim, hammer head, or hammer handle are defined in object-local coordinates. The median contact point of each finger must lie within the demonstrated region.

\noindent \textbf{Route and placement.}
Waypoints are defined in the table coordinate frame and shared across the ten query initial states of each task. They are neither translated with the object's initial position nor altered by camera changes. Waypoints are checked sequentially within the same valid hold; passing through each tolerance region for the required interval is sufficient, without a zero-velocity constraint. Placement is assessed after release using the criteria in Table~\ref{tab:supp_criteria}. 

\begin{figure*}[t]
\centering\includegraphics[width=0.9\textwidth]{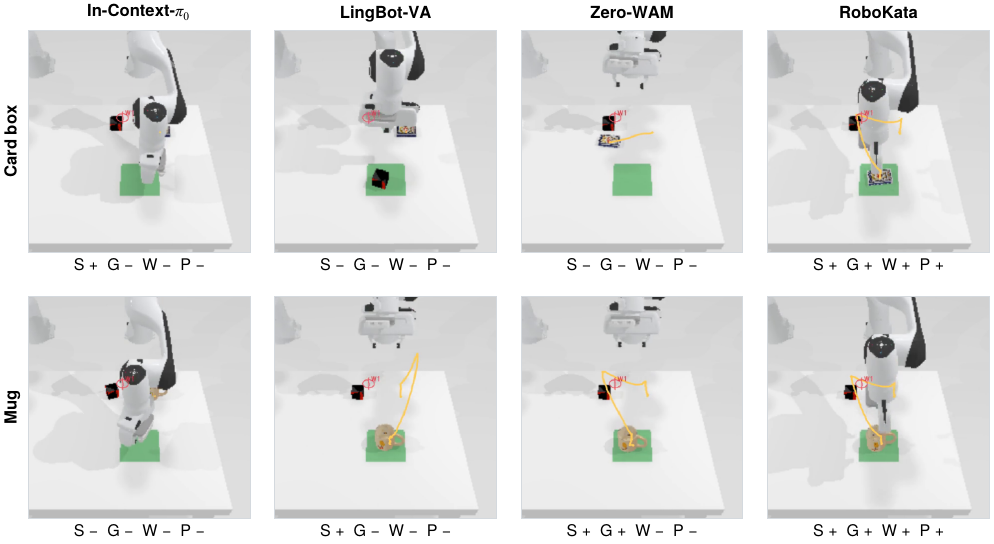}
\caption{\textbf{Matched queries separate selection, grasping and route following.} Each row begins from the same object poses for all methods. Final observations are overlaid with the accumulated target-object path and 2\,cm waypoint spheres. S, G, W and P denote selection, correct grasp, ordered waypoints and placement, with preceding stages required. A plus marks success and a minus failure. The top row exposes object-choice and grasp failures; the lower row exposes route errors after a successful grasp.}
\label{fig:supp_qual}
\end{figure*}

\section{Benchmarks and real-robot evaluation}
\label{sec:supp_protocols}

Unless otherwise specified below, our models use the architecture and optimizer settings in Sec.~\ref{sec:supp_impl}. The dataset-specific epoch counts and batch sizes below supersede the \bench training budget in Table~\ref{tab:supp_optimization}. We evaluate the final checkpoint of each run; published baseline results retain their original training protocols.

\subsection{Unseen simulation tasks}

\looseness=-1
We train separate models on RoboTwin~2.0 and IG-10K for 20 epochs with a global batch size of 64, and evaluate held-out tasks without further parameter updates or task-specific adaptation.

\noindent \textbf{RoboTwin~2.0.}
\looseness=-1
We use the public 43-task training split and evaluate on six held-out tasks after excluding open-microwave: placing an object on a scale, stamping a seal, moving a stapler to a pad, placing bread in a basket, placing an empty cup, and stacking three blocks. Open-microwave is excluded because of a reported simulation artifact, and all method averages use these same six retained tasks. Demonstration-conditioned methods receive human videos generated through HumanGen, while text-conditioned methods receive task instructions. Training does not use the counterfactual pairs constructed for \bench. Evaluation uses 100 rollouts per task for each of three seeds, giving 1,800 trials in total. WAN-Action, LingBot-VA, and Zero-WAM results are taken from the evaluation reported by Zero-WAM~\cite{zerowam} on the same retained tasks.

\noindent \textbf{IG-10K.}
We follow the C15 simulation protocol of the Imitator Game~\cite{imitatorgame}, using 15 training tasks with 3,000 robot episodes and 750 human demonstration videos. Evaluation covers five held-out tasks at four difficulty levels, with 10 rollouts per task--level pair. We average results equally across the 20 conditions. Baselines use the published C15 zero-shot results with the demonstration or text inputs specified by each method's original evaluation protocol.

\subsection{Real-robot evaluation}

We evaluate on a YAM Standard arm with a parallel gripper using Push-T, pick-and-place, and check-mark drawing. Zero-WAM and \method share the same training data: 50 demonstrations each for Push-T and pick-and-place, and 100 for drawing. Models are trained for 40 epochs with batch sizes of 8 for the first two tasks and 16 for drawing. Each method is evaluated on 25 trials per task, conditioned on a single human video without a text instruction. Fig.~\ref{fig:supp_real} shows representative demonstrations and executions.

Success is assessed from execution videos and final task states. Push-T requires the block to remain within 5\,cm and 0.4\,rad of the demonstrated target pose during the final second. Pick-and-place requires selecting, lifting, and placing the demonstrated object on the designated target region. Drawing requires a recognizable check mark at the lower right of the indicated colored box. The latter two tasks are assessed manually using these fixed criteria. Both methods use the same observation and control interface. Real-robot deployment uses five denoising steps and a nominal command rate of 30\,Hz, distinct from the 50-step, 50\,Hz simulation settings in Sec.~\ref{sec:supp_impl}. The first prediction executes 16 actions and subsequent predictions execute 32 actions.

\section{More Qualitative analysis}
\label{sec:supp_discussion}

Fig.~\ref{fig:supp_qual} compares four methods from matched query initial states. In the card-box example, LingBot-VA manipulates the distractor, while Zero-WAM fails to establish a valid grasp of the target object. In the mug example, Zero-WAM grasps the target but misses a waypoint, approaching within 3.50\,cm of its center. \method completes all four stages in both examples, illustrating the distinction between object selection, grasping, and route following.
The results also expose remaining limitations. The view-axis gain over Zero-WAM is only 2.0 percentage points, indicating only a modest improvement over the baseline under camera-view changes. Cross-embodiment adaptation improves ALOHA-conditioned performance at the expense of Franka-conditioned performance. Human-video transfer remains challenging: on IG-10K, \method achieves 7.5\% average success, below the 12.0\% of the text-conditioned baselines, whose successes are concentrated on Fold Box.
Our waypoint criterion measures ordered spatial constraints rather than exact trajectory reproduction. Together with grasp and placement checks, it evaluates demonstration following while allowing execution flexibility. 
The index analysis similarly indicates a soft temporal preference rather than precise frame alignment. Larger viewpoint changes, more diverse demonstrations, and longer task sequences remain important directions for future evaluation.
\par\parfillskip=\suppSavedParfill

\end{document}